\documentclass[letterpaper]{article} % DO NOT CHANGE THIS
\usepackage{aaai2027}  % DO NOT CHANGE THIS
\usepackage[hyphens]{url}  % DO NOT CHANGE THIS
\usepackage{graphicx} % DO NOT CHANGE THIS
\usepackage{natbib}  % DO NOT CHANGE THIS AND DO NOT ADD ANY OPTIONS TO IT
\usepackage{caption} % DO NOT CHANGE THIS AND DO NOT ADD ANY OPTIONS TO IT
\usepackage{algorithm}
\usepackage{algorithmic}

\usepackage{newfloat}
\usepackage{listings}
\DeclareCaptionStyle{ruled}{labelfont=normalfont,labelsep=colon,strut=off} % DO NOT CHANGE THIS
\floatstyle{ruled}
\newfloat{listing}{tb}{lst}{}
\floatname{listing}{Listing}

\usepackage{booktabs}

\usepackage{multirow}
\usepackage{graphicx}
\usepackage{enumitem}
\usepackage{amsmath}
\usepackage{amssymb} 
\usepackage{bm}
\usepackage{multirow}
\usepackage{multicol}
\usepackage{hhline}
\usepackage{xcolor}
\usepackage{colortbl} % For colored table rules
\definecolor{Gray}{gray}{0.9}
\usepackage[dvipsnames]{xcolor}
\usepackage{cancel}
\usepackage{comment}
\usepackage{cuted}  
\definecolor{goldenrod}{RGB}{184,134,11}          % dorado oscuro (goldenrod)
\definecolor{ObsDark}{RGB}{45,140,140}        % Aquamarine oscurecido
\definecolor{PredDark}{RGB}{205,120,50}       % Apricot oscurecido
\definecolor{OrchidDark}{RGB}{120,50,150} 
\usepackage{tikz}

\usepackage{tikz}
\usepackage{tabularx}
\usepackage{array}
\DeclareRobustCommand{\dashdotarrow}{%
  \tikz[baseline=-0.5ex]
    \draw[
      ->,
      line width=0.7pt,
      dash pattern=on 3pt off 1.3pt on 0.7pt off 1.3pt
    ]
    (0,0) -- (0.45,0);%
}
\usepackage{newfloat}
\usepackage{xcolor}
\title{DELTA: Dense Long-Term Action Anticipation \\ from Procedural Transcripts}
\author{
    Written by AAAI Press Staff\textsuperscript{\rm 1}\thanks{With help from the AAAI Publications Committee.}\\
    AAAI Style Contributions by Peter Patel Schneider,
    Sunil Issar,\\
    J. Scott Penberthy,
    George Ferguson,
    Hans Guesgen,
    Francisco Cruz\equalcontrib\corresponding,
    Marc Pujol-Gonzalez\equalcontrib\corresponding
}
\affiliations{
    \textsuperscript{\rm 1}Association for the Advancement of Artificial Intelligence\\
    1101 Pennsylvania Ave, NW Suite 300\\
    Washington, DC 20004 USA\\
    proceedings-questions@aaai.org
}

\title{DELTA: Dense Long-Term Action Anticipation\\ from Procedural Transcripts}
\author{
    Elena Bueno-Benito,
    Nicola Galliera,
    Mariella Dimiccoli
}
\affiliations{
    Institut de Rob\`otica i Inform\`atica Industrial, CSIC-UPC\\
    Llorens i Artigas 4-6, 08028 Barcelona, Spain\\
    \{ebueno, mdimiccoli\}@iri.upc.edu
}

\begin{document}

\maketitle

\begin{abstract}
Dense long-term action anticipation (DLTA) aims to predict future action sequences and their durations over long horizons. Existing approaches rely on costly frame-level temporal annotations for supervision. We investigate whether DLTA can instead be learned from video transcripts alone: ordered action sequences without temporal boundaries or duration labels. To this end, we introduce DELTA, the first framework for DLTA trained using only video transcripts. DELTA unifies temporal alignment, segmentation, and anticipation within a single encoder-decoder architecture, exploiting transcript supervision through three complementary objectives: weak temporal alignment, sequence-level consistency, and semantic grounding. 
Together, these objectives enable robust learning despite the absence of frame-level supervision. Experiments on three benchmark datasets establish the first weakly supervised baseline for DLTA. %Despite relying on substantially weaker annotations, DELTA matches and, in several settings, surpasses fully supervised methods. 
Despite relying on substantially weaker annotations, DELTA clearly outperforms the only prior weakly supervised method and narrows the gap to fully supervised methods, reaching comparable accuracy on Breakfast. 
Our analysis further shows that transcript-level supervision statistics reduce frequency bias and, combined with training-time video context, improve the anticipation of rare actions. %\footnote{\url{{https://github.com/elenabbbuenob/DELTA}}

%These findings suggest that transcript supervision is more than a cost-effective alternative to frame-level labels. Learning temporal alignment jointly from transcripts encourages models to capture procedural structure while avoiding over-reliance on frame-level supervision, mitigating frequency bias and improving generalization~\footnote{Code will be released upon acceptance.}.

%\vspace{-1em}
\end{abstract}

\begin{links}
    \link{Code}{https://github.com/elenabbbuenob/DELTA}
    %\vspace{-1em}
\end{links}

\section{Introduction}

\label{sec:intro}
Dense long-term action anticipation (DLTA) predicts the sequence and duration of future actions from a partially observed video. Unlike next-action prediction, which targets only the immediate future, DLTA must explain an extended horizon at frame-level resolution. It must recognize the ongoing procedure, infer its remaining steps, and estimate when each future action will occur. This capability is essential for intelligent systems that must plan and interact over time~\cite{he2024,dalal2025}.

Current DLTA methods learn from dense temporal annotations that assign an action label to every training frame, including those beyond the observation point~\cite{gong22LTA,nawhal2022LTA,zhong2023NAT,gong2024lta,mate2024lta}. Obtaining these labels is costly, particularly for long videos with fine-grained actions and ambiguous transitions. More importantly, dense annotations provide the temporal decomposition that the model is ultimately expected to infer. Although transcript supervision has been widely studied for temporal action segmentation (TAS)~\cite{Xu_Weak2024,Zhang2023,huang2026}, DLTA remains almost exclusively fully supervised. The closest prior work~\cite{zhang2021ltaweakly} combines densely annotated videos with weaker future-action labels and refines estimated boundaries through pseudo-labeling. It reduces annotation requirements, but still depends on temporally localized supervision.

\begin{figure*}[t]
    %\vspace{-2em}
    \centering    \includegraphics[width=0.8\linewidth]{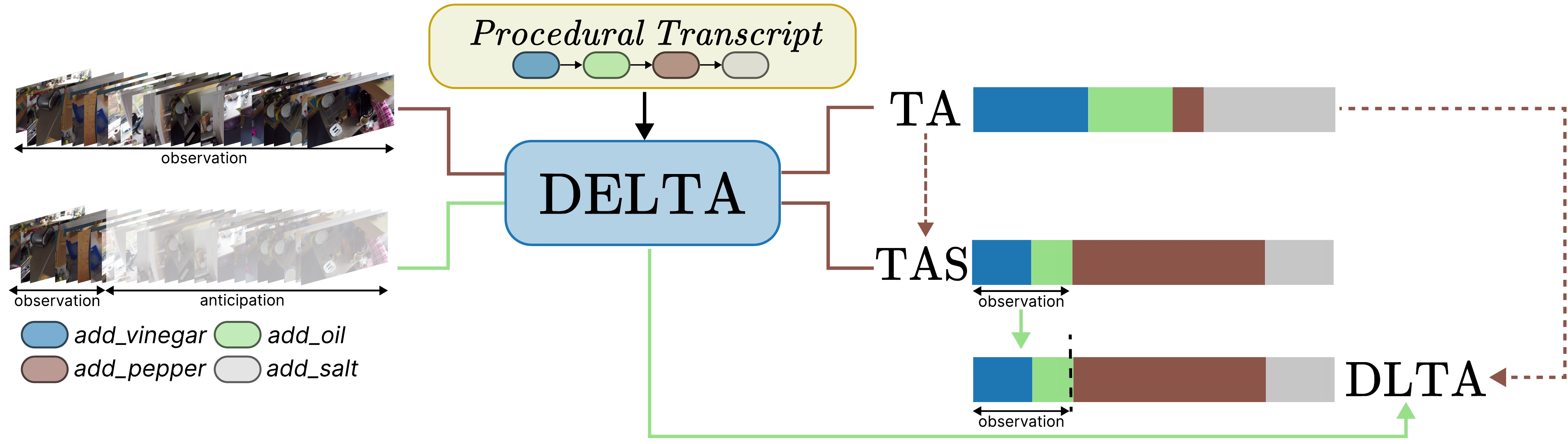}
    %\vspace{-1em}
    \caption{
    \textbf{Overview of DELTA.} \small Given a video and its procedural transcript — an ordered list of actions without temporal boundaries — a temporal alignment module (TA) turns the transcript into dense pseudo-labels for the full video. These pseudo-labels serve as training targets for the segmentation head (TAS) and the anticipation decoder (DLTA). TA and TAS see the full video (\textcolor{Brown}{brown line}); the decoder sees only the observed portion (\textcolor{OliveGreen}{green line}), so frame-level forecasts are learned from transcripts alone. Dashed arrows ($\dashrightarrow$) indicate supervision, ($\rightarrow$) data flow.}
    %\vspace{-1em}
    \label{fig:fig1}
\end{figure*}

This raises a key question: \textbf{can DLTA be learned from procedural transcripts alone?} A transcript specifies the ordered actions in a video but provides neither temporal boundaries nor duration labels. It is substantially cheaper to obtain than frame-level annotations while preserving the procedural structure needed for long-horizon anticipation. Learning exclusively from transcripts therefore requires jointly inferring temporal alignment, recognizing the observed procedure, and anticipating its continuation.

We introduce \textbf{DELTA}, the first transcript-only framework for DLTA. DELTA treats temporal alignment as a latent component of anticipation rather than as external supervision. In a unified encoder-decoder architecture, it jointly aligns transcript actions to video frames, segments the observed procedure, and anticipates the future. This coupling allows the temporal structure recovered through alignment and segmentation to support long-horizon prediction.
Because transcript supervision is ambiguous, we exploit three complementary objectives: \emph{Weak temporal alignment} produces frame-level pseudo-labels for segmentation and anticipation. \emph{Sequence-level consistency} enforces the transcript order without requiring boundaries. \emph{Semantic grounding} conditions video representations on action semantics through locally masked cross-modal attention. Together, these objectives exploit both the temporal and semantic information contained in transcripts, while reducing dependence on pseudo-label boundaries.

Across three benchmark datasets, Breakfast (BF), 50Salads (50S), and EGTEA Gaze+, DELTA establishes the first transcript-only baseline for DLTA. It clearly outperforms the only prior weakly supervised method and, despite using substantially weaker supervision, narrows the gap to fully supervised methods, reaching comparable average accuracy on Breakfast at an estimated $2.5\times$ lower annotation cost. Our analysis further suggests that transcript supervision induces a different learning bias from frame-level supervision: weighting the loss by transcript rather than frame statistics reduces frequency bias and improves the anticipation of rare actions.

%Whereas frame-level objectives implicitly emphasize frequent and long-duration actions, transcript supervision emphasizes ordered occurrences and procedural relations. 

%By jointly recovering the missing temporal alignment, DELTA learns how activities unfold rather than reproducing dominant frame-level statistics. Our analysis shows that this inductive bias mitigates frequency bias and improves generalization to infrequent actions, challenging the assumption that dense temporal labels are necessary for dense anticipation.

\noindent Our contributions are threefold:
\begin{itemize}
    \item We present the first study of DLTA trained exclusively from procedural video transcripts, eliminating the need for temporal boundaries and duration annotations.
    \item We propose DELTA, a unified encoder-decoder that jointly learns temporal alignment, segmentation, and dense anticipation through weak alignment, sequence-level consistency, and semantic grounding.
    \item We establish the first transcript-only DLTA benchmark across 
    three benchmark datasets (BF, 50S, EGTEA) and show that it narrows the gap to fully supervised methods.% We further analyze pseudo-label quality, the training-inference information flow, and frequency bias.
\end{itemize}

\section{Related Work}
\label{sec:related_work}

\begin{figure*}[t]
    %\vspace{-1em}
    \centering
    \includegraphics[width=0.8\linewidth]{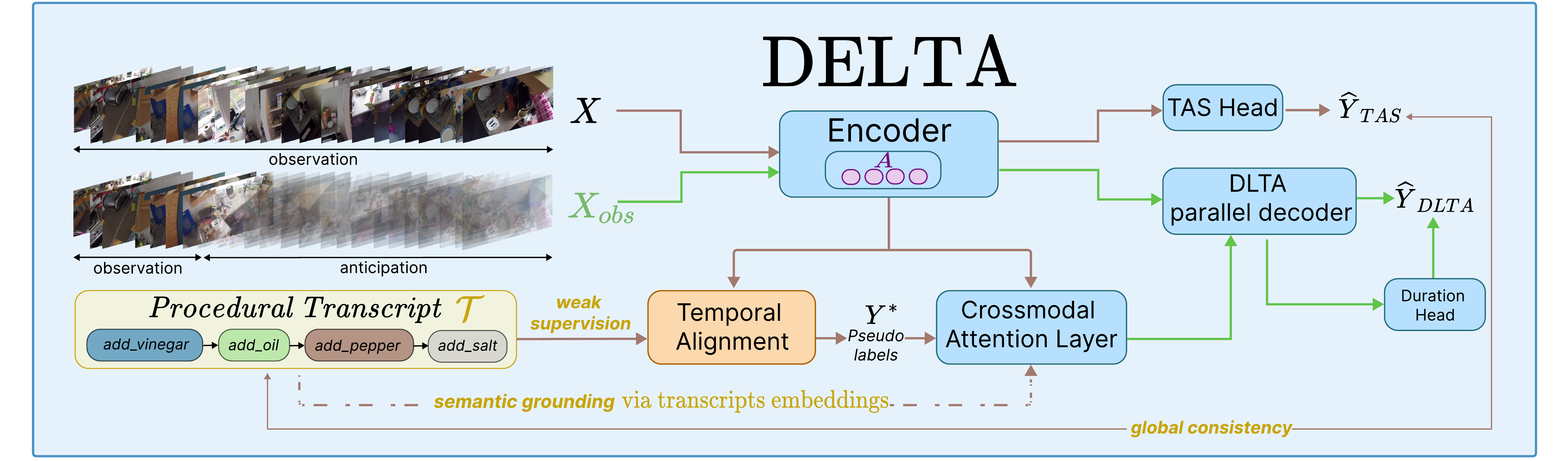}
    %\vspace{-0.4em}
    \caption{ \textbf{DELTA training framework.}\small The model receives the \emph{full} video $X$, learnable class tokens $\textcolor{OrchidDark}{A}$, and the procedural transcript $\textcolor{goldenrod}{\mathcal{T}}$. \textcolor{Brown}{Brown paths} carry the full video $X$ and \textcolor{OliveGreen}{green paths} carry only the observed prefix $\textcolor{OliveGreen}{X_{obs}}$. The TAS head predicts $\hat{Y}_{TAS}$ over the full video. At inference, only $\textcolor{OliveGreen}{X_{obs}}$ is encoded, and all transcript paths are skipped (and, during training, only by the observed-only variant DELTA$^{\star}$). The parallel decoder predicts the order of future actions from the observed semantic features, and the duration head predicts their lengths, yielding the dense forecast $\hat{Y}_{DLTA}$. The transcript $\textcolor{goldenrod}{\mathcal{T}}$ serves three roles. (i) As \emph{\textcolor{goldenrod}{weak supervision}} for temporal alignment, it drives the temporal alignment module, which emits dense pseudo-labels $Y^{*}$. These pseudo-labels supervise the TAS head ($\mathcal{L}_{align}$) and the anticipation decoder ($\mathcal{L}_{crf}$, $\mathcal{L}_{dur}$). (ii) As \emph{\textcolor{goldenrod}{global consistency}}, it constrains $\hat{Y}_{TAS}$ via $\mathcal{L}_{ctc}$. (iii) As \emph{\textcolor{goldenrod}{semantic grounding}}, its DistilBERT embeddings enter the cross-modal attention layer under a mask derived from $Y^{*}$; the dash-dotted path ($\dashdotarrow$) marks this text-embedding route. \textcolor{RoyalBlue}{Blue boxes} are trainable modules.}
    \label{fig:model_overview}
    %\vspace{-1.3em}
\end{figure*}

%~\cite{Xu_Weak2024,Zhang2023,huang2026}
%~\cite{Spurio2024,Bueno-Benito2025,ali2025}
%~\cite{Liu2023,huang2025,Bahrami2023,behrmann2022,aziere2025}
\noindent\textbf{Temporal Action Segmentation (TAS)} assigns an action label to every frame of a long, untrimmed video, and its methods are organized by supervision level. Fully supervised models are the most accurate but require dense frame-level annotation~\cite{Liu2023,Bahrami2023,Lu_2024, huang2025,aziere2025}. To reduce this cost, research has moved toward semi-/weakly-supervised~\cite{Xu_Weak2024,huang2026, Bueno-Benito2024} and unsupervised~\cite{Bueno-Benito2025,ali2025} settings. Of particular relevance, transcript-supervised methods recover frame labels from an ordered action list alone: TASL~\cite{Lu2021} learns transcript-aware union-of-subspaces representations and iteratively aligns them to the transcript, ATBA~\cite{Xu_Weak2024} aligns predictions to the transcript through a boundary detector and regularization, and HAL~\cite{huang2026} casts segmentation as a hierarchical causal process in which slowly varying latent actions govern fast visual dynamics. %Our grounding layer attends between frames and actions, but without frame-level labels: attention is restricted by an alignment-derived mask, and the grounded features serve anticipation rather than segmentation.

%~\cite{guo2024SAA,diko2024SAA}
%~\cite{zatsarynna2024lta,zatsarynna2025lta}
%~\cite{zhao2023lta,mittal2024LTA}
\noindent\textbf{Action anticipation} infers future actions from partial observations, and is commonly split by horizon~\cite{zhong2023AAsurvey}. Short-term approaches predict an action a few seconds ahead from low-level cues~\cite{guo2024SAA}, whereas \textit{Long-Term Anticipation} (LTA) forecasts sequences over extended horizons, facing long-range dependencies, autoregressive error accumulation, and the uncertainty of plausible futures~\cite{lai2024AAsurvey}. Early LTA work framed the task as duration-agnostic transcript prediction with transformer decoders~\cite{nawhal2022LTA}. More recent methods add object-centric representations~\cite{zhang2024lta} or Large Language Models~\cite{mittal2024LTA}, or ~\citet{kim2024LTA} anticipate symbolic action sequences from language without explicit timing. We instead address \textit{dense} LTA, which forecasts a frame-level labeling of a fixed future horizon. Introduced by~\citet{Farha2018LTA} with RNN and CNN models, dense LTA was extended with autoregressive uncertainty modeling~\cite{abu2019LTA}, cycle consistency between past and future~\cite{sener2020LTA}, and multi-scale temporal aggregation~\cite{abu2020LTA}. Recent methods are divided into \textit{deterministic} models, which output a single future: FUTR~\cite{gong22LTA} decodes all actions in parallel, ANTICIPATR~\cite{nawhal2022LTA} uses a two-stage pipeline, and \textit{stochastic} models, which model uncertainty through gated diffusion~\cite{zatsarynna2024lta, zatsarynna2025lta} or observation-dependent memory propagation~\cite{wasim2025}; ActFusion~\cite{gong2024lta} unifies TAS and LTA in a single diffusion framework. All of these methods are trained on dense frame-level labels.

\noindent\textbf{Reducing supervision for dense anticipation} has been addressed only once. \citet{zhang2021ltaweakly} combine a small set of fully labeled sequences with weak next-action labels and refine estimated boundaries through pseudo-labeling, but the weak subset still requires frame-level labels for the observed segment. We remove dense supervision entirely: DELTA is trained solely from transcripts. This also changes what the model learns. Frame-level objectives weight classes by their temporal extent and are therefore dominated by frequent, long-duration actions, whereas transcripts record each action occurence  once. Dense labels also provide the temporal decomposition the model should infer. %\textcolor{red}{We hypothesize that learning this structure from transcripts reduces dependence on frame-frequency statistics, and test this hypothesis in a controlled experiment.}

%~\cite{huang2015,mavroudi2018}
\noindent\textbf{Structured objectives for weak alignment.} Aligning video frames to transcripts without temporal boundaries has long relied on structured objectives. Early methods used Hidden Markov Models with Viterbi decoding~\cite{kuehne2016} and Dynamic Time Warping, later made differentiable~\cite{chang2021}. Connectionist Temporal Classification (CTC)~\cite{graves2012CTCloss} marginalizes over frame-to-label paths consistent with a transcript and was extended to weakly supervised segmentation by ECTC~\cite{huang2016} and attention-based models~\cite{ng2021weakly}. Conditional Random Fields (CRFs) model richer temporal dependencies~\cite{mavroudi2018} and have also been applied to dense anticipation~\cite{mate2024lta}. DELTA combines these signals in a transcript-only framework: alignment generates pseudo-labels, CTC enforces boundary-invariant sequence consistency, and a CRF structures the future prediction. Each objective supervises a shared representation. %The alignment stage is modular and can use any transcript aligner. We adopt ATBA~\cite{Xu_Weak2024} because it provides gradient-free online estimates from the shared encoder, avoiding a separate segmentation encoder such as HAL~\cite{huang2026}.

\section{Learning through Procedural Transcripts}
\label{sec:method}

DELTA, illustrated in Fig.~\ref{fig:model_overview}, learns to anticipate from a transcript that says \textbf{what happens} but \textbf{never when}. A temporal alignment module grounds each transcript action in the video, producing dense pseudo-labels that stand in for the frame-level annotation we do not have. These pseudo-labels train a segmentation head over the video the model observes and a parallel decoder over the future it must forecast. The transcript is then reused twice more: as a global constraint on the predicted action order, and as semantics injected into the visual features through locally masked cross-attention. %\textcolor{red}{The alignment module follows ATBA~\cite{Xu_Weak2024} and is not a contribution of this work; our contributions are what turns alignment into dense anticipation: pseudo future transcripts and durations supervising a CRF decoder and a duration head, CTC as a boundary-free sequence constraint, and alignment-masked grounding. Alignment gives \emph{when}, grounding \emph{what}, and anticipation \emph{what follows}.} %Alignment, segmentation, and anticipation are optimized jointly through a shared encoder, so that the temporal structure recovered from the transcript feeds into the forecast.

\subsection{Problem Definition}
A video is a sequence of $T$ frames with features $X=\{x_1,\dots,x_T\}\in\mathbb{R}^{T\times d}$, and $\mathcal{C}$ is the action vocabulary of the dataset. Its only annotation is a transcript $\mathcal{T}=[\mathcal{T}_1,\dots,\mathcal{T}_N]$, $\mathcal{T}_n\in\mathcal{C}$, which lists the $N$ action segments in order. Transcript and frames are therefore not aligned. Unlike the dense frame-level labeling $Y=[y_1,\dots,y_T]$ assumed by fully supervised methods, $\mathcal{T}$ is the only supervision available. % but gives no boundaries and no durations. 
 
Let $\alpha,\beta\in(0,1)$ with $\alpha+\beta\le 1$. The model sees $X_\text{obs}=\{x_1,\dots,x_{T_\text{obs}}\}$, $T_\text{obs}=\lfloor\alpha T\rfloor$, and returns two dense labelings: the segmentation of the observed part, $\hat{Y}_\text{TAS}=[\hat y_1,\dots,\hat y_{T_\text{obs}}]$, and the dense anticipation horizon, $\hat{Y}_\text{DLTA}=[\hat y_{T_\text{obs}+1},\dots,\hat y_{T_\text{obs}+T_\text{pred}}]$, with $\hat y_t\in\mathcal{C}$ and $T_\text{pred}=\lfloor\beta T\rfloor$. The decoder predicts the future as a sequence of actions with their relative durations, from which $\hat{Y}_\text{DLTA}$ is obtained.
 
To encode visual evidence and class-level priors jointly, we introduce learnable class tokens $A\in\mathbb{R}^{|\mathcal{C}|\times d}$ acting as latent action prototypes: the encoder receives $[A\parallel X]$ during training and $[A\parallel X_\text{obs}]$ at inference, when the transcript is unavailable. During training, an alignment module maps $\mathcal{T}$ onto the full video and produces dense pseudo-labels $Y^{*}=[Y^{*}_\text{obs},\,Y^{*}_\text{pred}]$, the only supervision reaching the segmentation and anticipation heads. The task is thus to learn:
\begin{equation}
f_\theta:\ (A,\,X_\text{obs})\ \longmapsto\ \big(\hat{Y}_\text{TAS},\,\hat{Y}_\text{DLTA}\big)
\end{equation}
without ground-truth boundaries or duration annotations.  

\subsection{Model Architecture}

\label{sec:architecture}
DELTA, illustrated in Fig.~\ref{fig:model_overview}, is a modular transformer-based architecture with the following five components: %a shared encoder, a weakly supervised temporal alignment module, a cross-modal grounding layer, a segmentation head, and a parallel anticipation decoder with a duration head.

\subsubsection{Encoder.} A transformer encoder with learnable positional embeddings and pyramid hierarchical local attention~\cite{vaswani2017} processes the class tokens and the full video: $
[\tilde{A},\tilde{X}]
=
\text{Enc}_\theta([A\parallel X]),$
where
$\tilde{A}\in\mathbb{R}^{|\mathcal{C}|\times d'}$ and
$\tilde{X}\in\mathbb{R}^{T\times d'}$ are the encoded class-token and frame representations, being $d'$ the dimension of the latent space. All training branches, for alignment, segmentation, and anticipation, operate on these shared representations. During training, the encoder processes the full video and the observed slice $\tilde{X}_\text{obs}$ is cropped \emph{after} encoding, so the full video and the transcript act as privileged information available only at training time~\cite{vapnik2009}. At inference, the encoder is applied to $X_{\mathrm{obs}}$. Processing the full video during training exposes the encoder to how the procedure continues beyond the observation point, enabling the decoder to anticipate the unseen future (training on the observed part alone gives comparable results DELTA$^\star$ in Sec.~\ref{sec:sota}).% at inference. %Training with the full video exposes the shared encoder to the complete procedural structure, allowing the decoder to anticipate beyond the observed portion.%The encoder operates on the full video rather than the observed frame features. Its representations thus encode how procedures continue past the observation point, which is what lets the decoder reason beyond what it receives at test time.

\subsubsection{Temporal alignment module.}
This module realizes alignment as a latent component of anticipation. Following the boundary detector of~\cite{Xu_Weak2024}, it scores candidate transitions from the current frame posteriors and assigns each transcript action to a temporal interval by dynamic programming, yielding dense pseudo-labels $Y^{*}$ that provide the frame-level supervision otherwise obtained from dense annotations.
 Since $Y^{*}$ is re-estimated at every iteration from a pool of competing candidates, boundaries migrate as the encoder improves instead of being fixed once in advance, which matters over long horizons where a single early error would otherwise propagate.
\subsubsection{TAS head.}
Let the segmentation head produce frame-level class probabilities $P\in[0,1]^{T\times|\mathcal{C}|}$ over the full video during training, via a linear classifier from the shared encoder features. During training, it operates on the full video $\tilde{X}$ and is supervised by $Y^{*}$. During inference, its predictions over the observed features $\tilde{X}_\text{obs}$ define $\hat{y}_i =\arg\max_{c\in\mathcal{C}}P(i,c),$ where $1\leq i\leq T_{\mathrm{obs}}.$ This head also stabilizes the encoder representations used for anticipation.

\subsubsection{Cross-modal grounding.}
Transcripts are usually exploited only as ordering constraints. We instead couple them with video features through a \emph{local} cross-modal mechanism. Let $G=[g_1,\dots,g_N]\in\mathbb{R}^{N\times d'}$ be the transcript embeddings, each obtained by applying a pre-trained language model~\cite{sanh2019} to the natural-language action label(768-d DistilBERT embeddings, linearly projected to $d'$). Given $\tilde{X}$ and $Y^{*}$, a binary mask $M\in\{0,1\}^{N\times T}$ restricts each action to a temporal neighborhood around its predicted occurrence. The cross-modal layer is defined as
\begin{equation}
G \leftarrow \mathrm{softmax}\!\left(\frac{GW_Q(\tilde{X}W_K)^{\top}}{\sqrt{d'}}+\log M\right)\tilde{X}W_V W_O,
\end{equation}
and is injected back into the encoded features by a gated residual update:
\begin{equation}
\tilde{X} \leftarrow \tilde{X} + M^{\top}\,\mathrm{diag}\big(\sigma(GW_g)\big)\,G,
\end{equation}
where $\sigma$ is a sigmoid gate, $W_Q,W_K,W_V,W_O\in\mathbb{R}^{d'\times d'}$ are standard query, key, value and output projection matrices (4 heads), and $W_g \in \mathbb{R}^{d' \times 1}$ is a gating projection.
% [REMOVED] W_Q,W_K,W_V\in\mathbb{R}^{d\times d} ... value projection matrices, and W_g \in \mathbb{R}^{d \times 1}
{During training, the decoder receives the observed part of these grounded features; the transcript is randomly dropped ($p{=}0.2$), so the decoder also learns from purely visual features. At inference there is no transcript: the layer is skipped, and the decoder receives the visual features of $X_\text{obs}$.

\subsubsection{DLTA parallel decoder and duration head.}
The decoder receives the observed portion of the shared, semantically grounded representation, $Z=\mathrm{Dec}_\theta\big(Q,\tilde{X}_\text{obs}\big),$ where $Q=[q_1,\dots,q_K]$ is a fixed set of learnable segment queries that attend to $\tilde{X}_\text{obs}$ by cross-attention to hypothesize future action segments, and $Z\in\mathbb{R}^{K\times |\bar{\mathcal{C}}|}$ collects the resulting logits over $\bar{\mathcal{C}}=\mathcal{C}\cup\{\texttt{<EOS>},\texttt{pad}\}$; query slots after \texttt{<EOS>} take the padding symbol \texttt{pad}}. Decoding terminates at the \texttt{<EOS>} token, so the number $\hat K\le K$ of anticipated actions is inferred rather than fixed. A linear-chain CRF~\cite{mate2024lta} over the query sequence enforces smooth, semantically valid progressions, compensating for the fragmented transitions that transformers tend to produce. A duration head regresses one length per query from its decoded representation and its predicted action distribution, normalized over the predicted segments. Predicted order and normalized lengths together constitute the dense forecast $\hat{Y}_\text{DLTA}$.
%\begin{equation}
%\hat d_i=\frac{\exp(r_i)}{\sum_{j=1}^{\hat K}\exp(r_j)},\qquad \sum_{i=1}^{\hat K}\hat d_i=1 ,
%\end{equation}
%where $r_i$ is the raw output of the head. 

%\input{tables/sota}

\subsection{Training Objective}

\subsubsection{Weak temporal alignment.} To train reliably from the pseudo-labels $Y^{*}$, we adopt three regularizers from~\cite{Xu_Weak2024}: (1) a frame-wise cross-entropy that supervises per-frame predictions with $Y^{*}$; (2) a video-level multi-label loss that supervises class presence, and is thus invariant to boundary placement; and (3) a global--local contrast that pulls each class token toward the centroid of its assigned frames.  Their weighted sum defines $\mathcal{L}_\text{align}$, and we set $\mathcal{L}_\text{A}=\gamma_1\mathcal{L}_\text{align}$ (details in Supp. Mat.).
 
\subsubsection{Transcript-consistent segmentation.}
Frame-wise pseudo-label supervision commits to a single estimated alignment. We therefore use CTC to enforce consistency with the complete transcript while marginalizing over all valid temporal alignments without committing to boundaries~\cite{graves2012CTCloss}. Let $\mathcal{B}$ be the operator that removes blank symbols $\varnothing$ and consecutive repetitions, and let $\mathcal{B}^{-1}(\mathcal{T})$ be the set of all frame-level paths that collapse to the transcript $\mathcal{T}$. The sequence-consistency loss is
\begin{equation}
\mathcal{L}_\text{ctc}=-\log\!\!\sum_{\pi\in\mathcal{B}^{-1}(\mathcal{T})}\ \prod_{t=1}^{T} \tilde{P}_{t,\pi_t},
\end{equation} 
with paths drawn from $\mathcal{C}\cup\{\varnothing\}$. The blank adds no parameters: a fixed logit of $0$ is appended to the TAS logits, giving $\tilde{P}$ over $|\mathcal{C}|{+}1$ classes, while $P$ remains defined over $\mathcal{C}$. The two supervisions are complementary: the alignment loss fixes \emph{where} each action occurs, whereas $\mathcal{L}_\text{ctc}$ constrains only \emph{in which order}, so it provides a boundary-free signal and regularizes toward the set of all valid alignments rather than one estimate. We set $\mathcal{L}_\text{TAS}=\gamma_2\mathcal{L}_\text{ctc}$.
 
\subsubsection{Structured dense anticipation.} 
Future targets come from the same alignment: collapsing the unobserved part of $Y^{*}$ gives the pseudo future transcript $\mathcal{T}^{*}=\mathcal{B}(Y^{*}_\text{pred})$, terminated by \texttt{<EOS>} and padded with \texttt{pad} to length $K$, and its segment lengths relative to $T-T_\text{obs}$ give the target durations $d^{*}_i$. A linear-chain CRF with learnable transitions $\Phi$ scores a candidate future $c$ by $s(Z,c)=\sum_k Z_{k,c_k}+\sum_k \Phi_{c_k,c_{k+1}}$ and is trained by
\begin{equation}
\mathcal{L}_\text{crf}=\log\!\sum_{c'}e^{s(Z,c')}-s\big(Z,\mathcal{T}^{*}\big),
\end{equation}
where $c'$ ranges over $\bar{\mathcal{C}}^{K}$ and only \texttt{pad} can follow \texttt{<EOS>} or \texttt{pad}. Because $\Phi$ is shared across activities, it captures which actions follow which at the level of the procedure rather than the individual video, complementing CTC at the frame level. With no ground-truth durations, the duration head is supervised by the alignment-implied extents:
\begin{equation}
\mathcal{L}_\text{dur}=\frac{1}{|\mathcal{V}|}\sum_{i\in\mathcal{V}}\big(\hat d_i-d^{*}_i\big)^{2},\quad \mathcal{V}=\{i:\mathcal{T}^{*}_i\neq\texttt{pad}\},
\label{eq:dur_loss}
\end{equation}
a weak temporal regularizer that discourages implausible segment lengths rather than a precise per-instance predictor. The anticipation loss is $\mathcal{L}_\text{DLTA}=\mathcal{L}_\text{seq}+\gamma_3\mathcal{L}_\text{dur}$, where $\mathcal{L}_\text{seq}$ adds to $\mathcal{L}_\text{crf}$ the bi-directional action-context regularizers of~\cite{mate2024lta} (Supp.\ Mat.).

\subsubsection{Full objective.}
The complete objective is
$\mathcal{L}=\mathcal{L}_\text{A}+\mathcal{L}_\text{TAS}+\mathcal{L}_\text{DLTA}$, where $\mathcal{L}_\text{A}$ aligns the transcript to the frames, $\mathcal{L}_\text{TAS}$ makes the transcript actionable on the video, and $\mathcal{L}_\text{DLTA}$ enforces long-horizon structure on the future using targets derived exclusively from $Y^{*}$. All three update the shared encoder. At inference, the transcript, the full video, the alignment module, and the pseudo-labels are discarded. %, but the encoder weights they shaped remain: alignment makes frame features action-discriminative, CTC makes them stable within a segment and sharp at boundaries, and grounding anchors them to the action semantics, so the observed features already encode the ongoing action and its boundaries.

\section{Experiments}
\label{sec:experiments}
\subsection{Experimental Setup}

\subsubsection{Datasets.}
We evaluate on three standard benchmarks. \textit{BF}~\cite{breakfastDataset} contains 1{,}712 videos of 52 subjects performing breakfast activities, annotated with 48 fine-grained actions over 10 coarse activities; videos average 2.3 minutes and the action distribution is strongly long-tailed~\cite{ding2022tas}. \textit{50S}~\cite{50sdataset} comprises 50 top-view recordings of salad preparation, over four hours of footage across 17 fine-grained actions, with longer videos and roughly 20 action instances each. \textit{EGTEA Gaze+}~\cite{EGTEA} provides 28 hours of egocentric video with 10.3K action instances spanning 19 verbs, 51 nouns, and 106 verb-noun classes. For all datasets, we use pre-extracted 2048-dimensional I3D features~\cite{i3dfeatures} as the visual input $X$.

\vspace{-0.5em}
\subsubsection{Metrics.}

For \textit{BF} and \textit{50S}, we report Mean over Classes (MoC) accuracy, which computes frame-wise accuracy per class and averages it across classes~\cite{Farha2018LTA}. Anticipation is evaluated at different horizons: the model observes an initial portion of the video ($\alpha = 20\%$ or $30\%$) and predicts the next $\beta = 10\%, 20\%, 30\%$, or $50\%$ of the sequence. Results are averaged over four standard splits for BF and five for 50S. For \textit{EGTEA Gaze+}, we adopt mean Average Precision (mAP) following the multi-label classification protocol of \citet{EGOTOPO}, where $\alpha \in \{25\%, 50\%, 75\%\}$ of each video is observed, and the remaining segment ($100\%-\alpha$) is predicted. We report mAP over all actions (All), low-shot (Rare), and many-shot (Freq.) classes, restricting evaluation to verb prediction. This is a different task from dense anticipation on BF and 50S, and EGTEA is therefore reported separately

\vspace{-0.5em}
\subsubsection{Implementation details.}
%Action names are embedded with DistilBERT~\cite{sanh2019}, and the CRF follows \citet{mate2024lta}. 
Training follows two stages, since the decoder targets come from the alignment: 
the first stage trains $\mathcal{L}_{A}$ (after a $\mathcal{L}_\text{vid}$ warm-up~\cite{Xu_Weak2024}); the second adds $\mathcal{L}_{TAS}$ and $\mathcal{L}_{DLTA}$. Architecture, hyperparameters, and training curves are in the Supp.\ Mat.

\begin{table*}[t]
\centering
\small
\setlength{\tabcolsep}{4.2pt}
 
\begin{tabular}{l l l c c c c c c c c c}
\toprule
\multirow{2}{*}{Dataset} & \multirow{2}{*}{Supervision} & \multirow{2}{*}{Method} &
\multicolumn{4}{c}{Obs 20\%} & \multicolumn{4}{c}{Obs 30\%}&
\multirow{2}{*}{Avg.} \\
\cmidrule(lr){4-7} \cmidrule(lr){8-11}
 & & & 10\% & 20\% & 30\% & 50\% & 10\% & 20\% & 30\% & 50\% \\
\midrule
\multirow{6}{*}{50S}
& \multirow{4}{*}{\shortstack[l]{Frame labels}}
 & Cycle Cons.~\cite{abu2020LTA} & 34.76 & 28.41 & 21.82 & 15.25 & 34.39 & 23.70 & 18.95 & 15.89 & 24.15\\
& & FUTR~\cite{gong22LTA} & 39.55 & 27.54 & 23.32 & 17.77 & 35.15 & 24.85 & 24.22 & 15.26 & 25.96 \\
& & ObjectPrompt~\cite{zhang2024lta} & 37.40 & 28.90 & 24.20 & 18.10 & 28.00 & 24.00 & 24.30 & 19.30 & 25.53\\
& & ActFusion~\cite{gong2024lta} & 39.55 & 28.60 & 23.61 & 19.90 & 42.80 & 27.11 & 23.48 & 22.07 & 28.39\\
\cmidrule(lr){2-12}
& \multirow{2}{*}{\shortstack[l]{Weak}}
  & WS-DA\textsuperscript{\dag}~\cite{zhang2021ltaweakly} & - & - & - & - & 21.30 & - & - & - & -\\
  
& & \cellcolor{gray!20}\textbf{DELTA$^{\star}$} & \cellcolor{gray!20}29.11 & \cellcolor{gray!20}23.01 & \cellcolor{gray!20}18.54 & \cellcolor{gray!20}14.18 & \cellcolor{gray!20}\textbf{31.55} & \cellcolor{gray!20}24.89 & \cellcolor{gray!20}21.23 & \cellcolor{gray!20}16.88 & \cellcolor{gray!20}22.42 \\
& & \cellcolor{gray!20}\textbf{DELTA} & \cellcolor{gray!20}24.90 & \cellcolor{gray!20}21.12 & \cellcolor{gray!20}19.00 & \cellcolor{gray!20}14.45 & \cellcolor{gray!20} 27.67 & \cellcolor{gray!20}25.32 & \cellcolor{gray!20}20.27 & \cellcolor{gray!20}14.65 & \cellcolor{gray!20}20.92\\
\midrule
\multirow{6}{*}{BF}
& \multirow{4}{*}{\shortstack[l]{Frame labels}}
 & Cycle Cons.~\cite{abu2020LTA}  & 25.88 & 23.42 & 22.42 & 21.54 & 29.66 & 27.37 & 25.58 & 25.20 & 25.13\\
& & FUTR~\cite{gong22LTA} & 27.70 & 24.55 & 22.83 & 22.04 & 32.37 & 29.88 & 27.49 & 25.87 & 26.59\\
& & GTDA (det.)~\cite{zatsarynna2024lta} & 28.80 & 26.30 & 25.80 & 26.00 & 35.50 & 32.90 & 30.50 & 29.60 & 29.43\\
& & ActFusion~\cite{gong2024lta} & 28.25 & 25.52 & 24.66 & 23.25 & 35.79 & 31.76 & 29.64 & 28.78 & 28.45\\
\cmidrule(lr){2-12}
& \multirow{2}{*}{\shortstack[l]{Weak}}
  & WS-DA\textsuperscript{\dag}~\cite{zhang2021ltaweakly} & - & - & - & - & 15.65 & - & - & - &-\\

  & & \cellcolor{gray!20}\textbf{DELTA$^{\star}$} & \cellcolor{gray!20}27.37 & \cellcolor{gray!20}25.57 & \cellcolor{gray!20}24.67 & \cellcolor{gray!20}23.63 & \cellcolor{gray!20}34.04 & \cellcolor{gray!20}31.33 & \cellcolor{gray!20}30.03 & \cellcolor{gray!20}28.03 & \cellcolor{gray!20}28.08  \\
  
& & \cellcolor{gray!20}\textbf{DELTA} & \cellcolor{gray!20}27.47 & \cellcolor{gray!20}26.21 & \cellcolor{gray!20}21.62 & \cellcolor{gray!20}20.53 & \cellcolor{gray!20}\textbf{40.28} & \cellcolor{gray!20}35.76 & \cellcolor{gray!20}31.67 & \cellcolor{gray!20}28.79 & \cellcolor{gray!20}29.03\\

\bottomrule
\end{tabular}
%\vspace{-1em}
\caption{Deterministic dense anticipation (MoC) on BF and 50S. Methods trained with frame labels are stronger-supervision references, not matched baselines; WS-DA\textsuperscript{\dag} also uses frame labels for the observed segment. DELTA$^{\star}$ crops the observed part before encoding during training. Same I3D features, splits, and protocol; supervised results from the original papers.}

\label{tab:comparative_results}
%\vspace{-1em}
\end{table*}

\subsection{Comparison with the State of the Art}
\label{sec:sota}

\begin{table}[t]
\centering
\small
\setlength{\tabcolsep}{3.5pt}

\begin{tabular}{l cc cc}
\toprule
& \multicolumn{2}{c}{BF} & \multicolumn{2}{c}{50S} \\
\cmidrule(lr){2-3}\cmidrule(lr){4-5}
Method & Mean & Top-1 & Mean & Top-1 \\
\midrule
GTDA~\cite{zatsarynna2024lta}  & 24.18 & 48.86 & 19.14 & 47.50 \\
MANTA~\cite{zatsarynna2025lta} & 27.91 & 52.69 & 21.04 & 49.09 \\
MixANT~\cite{wasim2025}        & 29.46 & 54.08 & 22.85 & 51.84 \\
\midrule

\rowcolor{gray!20} \rowcolor{gray!20}DELTA$^{\star}$ & 25.42& 40.22 &22.01 &30.89 \\
\rowcolor{gray!20} DELTA & 29.37 & 37.15 & 19.11 & 28.51 \\
\bottomrule
\end{tabular}
\vspace{-0.7em}
\caption{\small Stochastic protocol (S=25 samples), MoC averaged over the eight $(\alpha,\beta)$ settings. Top-1 selects the best sample against the ground truth and is not comparable with deterministic accuracy. Baselines use frame labels. $^{\star}$ Observed part cropped before encoding during training. Full results in the Supp. Mat.}
\label{tab:stochastic}
%\vspace{-1em}
\end{table}

\begin{table}[t]
\centering
\small

\begin{tabular}{l ccc}
\toprule
Model & All & Freq. & Rare \\
\midrule
\color{gray}Timeception & \color{gray}74.10 & \color{gray}79.70 & \color{gray}59.70 \\
\color{gray}Anticipatr & \color{gray}76.80 & \color{gray}83.30 & \color{gray}55.10 \\
\midrule

\rowcolor{gray!15}
DELTA$^{\star}$ & 65.10 & 74.40 & 41.10 \\
\rowcolor{gray!15}
DELTA & 65.37 & 73.46 & 60.11 \\

\bottomrule
\end{tabular}
\caption{\small Results on EGTEA (multi-label verb mAP, a different protocol from BF/50S) compared to supervised models: Timeception~\cite{hussein2019} and Anticipatr~\cite{nawhal2022LTA}. $^{\star}$Observed part cropped before encoding during training.}
\vspace{-0.7em}
\label{tab:egtea}
%\vspace{-2em}
\end{table}

%~\cite{farha2019,sener2020LTA,gong22LTA,gong2024lta}
We follow the standard protocol of~\citet{farha2019}. Deterministic results on BF and 50S are reported in Tab.~\ref{tab:comparative_results}, stochastic results in Tab.~\ref{tab:stochastic}, and EGTEA results in Tab.~\ref{tab:egtea}. Unlike fully supervised approaches, DELTA is trained exclusively from ordered action transcripts, without frame-level labels, temporal boundaries, or duration annotations. All methods use the same I3D features, splits, $(\alpha,\beta)$, and evaluation; the only difference is the supervision. Fully supervised methods are therefore reported as stronger-supervision references, and WS-DA as the closest weakly supervised comparison. DELTA substantially outperforms WS-DA, which still requires frame-level supervision for the observed video. These gains establish the first transcript-only DLTA benchmark and show that dense anticipation can be learned without temporally localized supervision.

%On BF, deterministic DELTA achieves the best average accuracy, $+0.6\%$, surpassing the strongest supervised baseline, ActFusion~\cite{gong2024lta} and obtains the best results for all prediction horizons under $30\%$ observation. 
On BF, deterministic DELTA reaches an average MoC comparable to the strongest fully supervised references, ActFusion and GTDA, and exceeds ActFusion at all horizons under $30\%$ observation. Like ActFusion, which also segments the observed past (Tab.~3 of the ActFusion paper), DELTA benefits from longer observation windows, whereas some supervised baselines degrade.

%On 50S, DELTA remains below fully supervised methods, reflecting the greater difficulty of recovering reliable boundaries and durations from transcripts in videos with frequent transitions and higher temporal variability.

On 50S, the gap to full supervision remains large: with fewer training videos ($40$ vs.\ $1{,}460$), more segments per video (${\sim}20$ vs.\ ${\sim}7$) and longer videos, alignment is harder, and pseudo-labels are less accurate (MoF $61.9$ vs.\ $72.0$), as in weakly supervised segmentation~\cite{CDFL}. Training without future frames (DELTA$^{\star}$) gives comparable averages on both datasets, so the results do not rely on privileged future context.

Under the stochastic protocol (Tab.~\ref{tab:stochastic}), DELTA's Mean MoC is on par with MixANT on BF and with GTDA on 50S. Its Top-1 MoC is much lower, because its samples are the best CRF sequences, which are less diverse than diffusion or state-space samples. Observed-only training (DELTA$^{\star}$) trades Mean for Top-1 MoC on BF, whereas on 50S it improves both, with a Mean MoC above GTDA and MANTA.

On EGTEA, supervised methods retain an advantage overall, while DELTA is on par with the best Rare-class mAP. Two controlled ablations locate the source of this result (in Supp.\ Mat.). With identical ground-truth labels, weighting the loss by transcript instead of frame frequencies raises Rare mAP from $42.1$ to $56.7$: part of the frequency bias comes from the supervision statistics, since each transcript occurrence contributes once rather than in proportion to its duration. Without training-time full-video context (DELTA$^{\star}$), All and Freq.\ are unchanged but Rare drops to $41.1$. The rare-verb result thus comes from transcript supervision combined with training-time full-video context.

%This result supports the hypothesis that transcript supervision reduces dependence on frame-frequency statistics: each transcript occurrence contributes once, rather than in proportion to its temporal duration. Overall, DELTA establishes the first transcript-only DLTA benchmark and shows that dense anticipation can be learned without temporal annotations. %\textcolor{blue}{while identifying accurate transcript-to-frame alignment as the main remaining limitation.}

\begin{table}[t]

\centering
\footnotesize
\setlength{\tabcolsep}{2.0pt}
    \begin{tabular}{l cccc cccc c}
    \toprule
    \multirow{2}{*}{Model} &
    \multicolumn{4}{c}{Obs 20\%} &
    \multicolumn{4}{c}{Obs 30\%} &
    \multirow{2}{*}{Avg.} \\
    \cmidrule(lr){2-5} \cmidrule(lr){6-9}
    & 10\% & 20\% & 30\% & 50\% & 10\% & 20\% & 30\% & 50\% & \\
    \midrule
    \multicolumn{10}{l}{\emph{50S}}\\
    \cellcolor{gray!15}DELTA  & \cellcolor{gray!15}33.8 & \cellcolor{gray!15}27.9 & \cellcolor{gray!15}25.0 & \cellcolor{gray!15}22.2 & \cellcolor{gray!15}34.5 & \cellcolor{gray!15}33.3 & \cellcolor{gray!15}29.4 & \cellcolor{gray!15}22.2 & \cellcolor{gray!15}\textbf{28.5}\\
    w/o CTC & 32.3 & 29.3 & 25.2 &21.0  & 34.2 &32.5  & 29.1  &19.7  &27.9  \\
    simple att. & 31.1 & 26.8 &24.3  & 21.8 & 33.6 & 33.1 &29.3  &21.7  & 27.7 \\
    \arrayrulecolor{gray!25}
    \cmidrule(lr){1-10}
    \arrayrulecolor{black}
    w/o duration & 31.1& 29.2 & 24.7 & 20.2 & 38.2 & 33.8 & 29.2 &  19.8 &28.3\\
    w/o cross-att &30.2  & 28.2 & 25.0 & 20.7  &33.2  & 32.2 & 28.8 & 19.5 &27.2\\
    w/o CRF & 26.4 & 26.2 & 21.0 & 16.0 & 35.8  &  25.7 &  21.1 & 13.3 &  23.2 \\
    \midrule
    \multicolumn{10}{l}{\emph{BF}}\\
    \cellcolor{gray!15}DELTA & \cellcolor{gray!15}37.2 & \cellcolor{gray!15}32.9  & \cellcolor{gray!15}31.7 & \cellcolor{gray!15}30.5 & \cellcolor{gray!15}45.7 & \cellcolor{gray!15}41.9  & \cellcolor{gray!15}39.1  & \cellcolor{gray!15}38.3 & \cellcolor{gray!15}\textbf{37.2} \\
    w/o CTC & 36.0  & 31.7 & 31.0 & 30.1 & 44.2 & 41.4 & 38.8 & 37.6 & 36.4 \\
    simple att.  & 30.4 & 26.7 & 27.0 & 27.9 & 42.7 & 38.7 & 37.1 & 36.7 & 33.4 \\
   \arrayrulecolor{gray!25}
    \cmidrule(lr){1-10}
    \arrayrulecolor{black}
    w/o duration & 34.1 & 30.4  &27.6& 22.5 & 46.6 & 41.7  &  37.1& 30.8 & 33.9\\
    w/o cross-att  & 31.7 & 27.5 & 25.8 & 24.8 &39.9 & 35.5 & 33.1 & 33.6 &  31.5 \\
    w/o CRF& 39.7 & 33.1 &28.1  & 20.0 & 47.2 & 40.2 &  32.9& 22.9 & 33.0\\
    \bottomrule
    \end{tabular}
%\vspace{-0.7em}
\caption{Ablation study on alignment/TAS supervision and DLTA modules on 50S and BF.}
\label{tab:ablation_tab}
%\vspace{-2em}
\end{table}

 \vspace{-0.5em}
\subsection{Ablation Study}
\label{sec:ablation}
We ablate DELTA on BF and 50S using the same Top-1 MoC protocol for all variants (Tab.~\ref{tab:ablation_tab}). The experiments isolate sequence-level consistency, semantic grounding, structured future decoding, and duration supervision.
  
\vspace{-0.5em}
\subsubsection{Sequence-level consistency.}
Removing the CTC objective degrades accuracy on both datasets, especially at long horizons, where a misplaced pseudo-label boundary would otherwise propagate through the forecast. Only $\mathcal{L}_{A}$ commits to an estimated alignment, whereas CTC marginalizes over all frame-level paths consistent with the transcript, limiting the propagation of alignment errors to the anticipation targets.

\vspace{-0.5em}
\subsubsection{Semantic grounding.}
We compare three variants: our locally masked cross-modal attention, the same attention without the temporal mask (w/cross-att simplex), and no transcript grounding (w/o cross-att). Performance follows the same ordering on both datasets: $\text{no grounding} < \text{unconstrained attention} < \text{local transcript grounding}$. Relative to DELTA, removing grounding decreases average MoC by $1.3$ points on 50S and $5.7$ points on BF, while unconstrained attention reduces it by $0.8$ and $3.8$ points, respectively. Thus, text embeddings alone are insufficient: the transcript-derived temporal mask prevents actions from attending to visually similar but procedurally unrelated frames, while gated fusion controls how semantic information modifies the visual representation.

\vspace{-0.5em}
\subsubsection{Structured anticipation and durations.}
Removing the CRF causes the sharpest long-horizon drop: $5.3$ points on 50S and $4.2$ points on BF. It confirms its role in enforcing coherent action progressions rather than local accuracy. Removing the duration objective decreases average MoC by $0.2$ points on 50S and $3.3$ points on BF. Its effect is more visible at $\beta=50\%$. %, where it provides gains of $1.9$-$2.4$ points on 50S and $7.5$--$8.0$ points on BF. 
Because targets are derived from pseudo-label extents rather than ground-truth boundary annotations, our duration loss acts as a soft temporal regularizer rather than a strict duration estimator. This limitation is not unique to weak transcript supervision: as Fig.~\ref{fig:qualitative} shows, fully supervised approaches exhibit similar boundary errors, indicating that exact duration prediction remains a broader open challenge in long-term action anticipation.
  
Together, the ablations show that DELTA requires both transcript-aware representation learning and structured anticipation. CTC and cross-modal grounding reduce sensitivity to alignment errors, whereas the CRF and duration objective preserve temporal coherence over extended horizons.

 \begin{figure}[th]
\centering
    \includegraphics[width=0.7\linewidth]{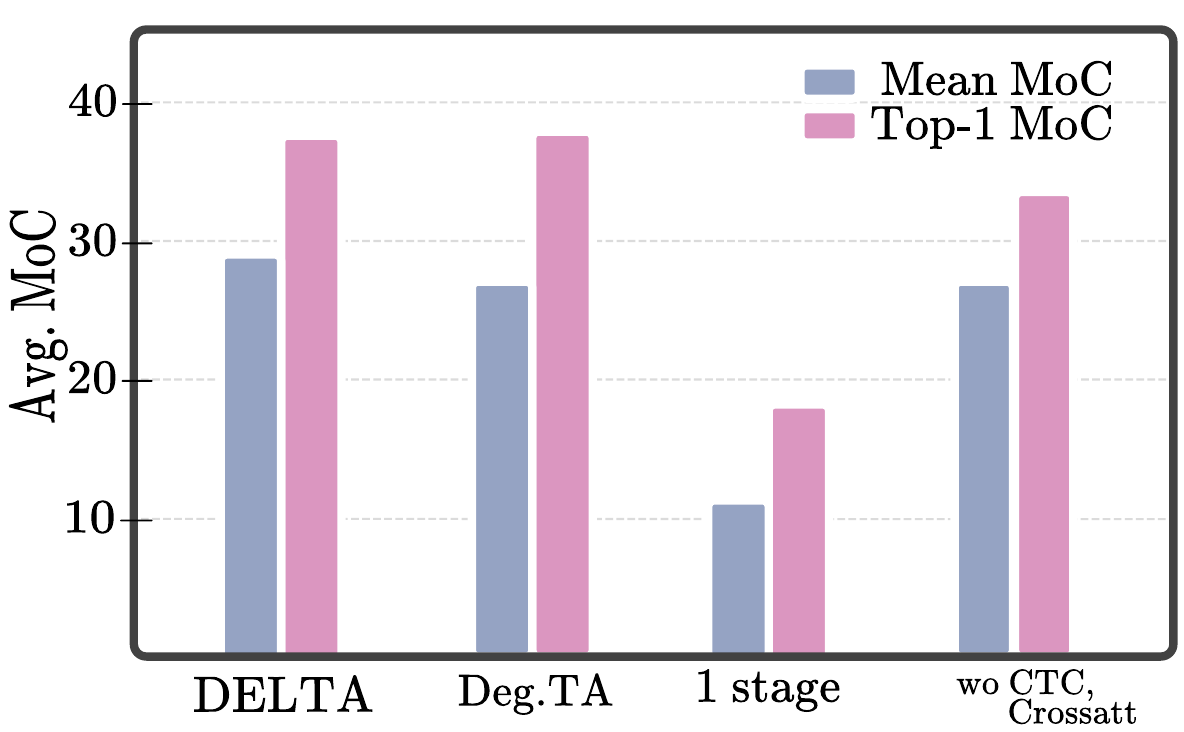}
     %\vspace{-1em}
  \captionof{figure}{\textbf{Robustness analysis on BF.} DELTA vs.\ degraded DELTA alignment (deg.TA),
  without transcript-aware supervision (w/o ctc, cross-att), and single-stage training (1 stage).}
  \label{fig:grafica_analysis}
   %\vspace{-1em}
\end{figure} 
 \subsection{Analysis of Transcript Supervision}
To quantify the origin of the gains of DELTA, Fig.~\ref{fig:grafica_analysis} analyzes three factors: 
the alignment quality (\textbf{deg-TA}), 
the impact of transcript-aware supervision (\textbf{w/o CTC, cross-att}), and the training strategy (\textbf{1-stage}). 
A sensitivity analysis of the loss weights ($\gamma_{1}$, $\gamma_{2}$, and $\gamma_{3}$), their convergence curves, and additional results are provided in the Supp. Mat. 

% \vspace{-0.5em}
\subsubsection{Robustness to alignment quality.}
To evaluate sensitivity to pseudo-label quality, we deliberately degrade the alignment module by retaining only the video-level loss. As expected, performance decreases compared to the full configuration by roughly $-1.5\%$ Mean MoC on average. However, the degradation remains gradual rather than catastrophic. This indicates that the anticipation module, supported by CTC and crossmodal attention, is robust to moderately noisy pseudo-labels. Measured against the ground truth (evaluation only), pseudo-label MoF rises during the first stage from $41.7$ to $72.0$ on BF and from $20.7$ to $61.9$ on 50S, and F1@50 keeps improving in the second stage ($55.6$ / $46.9$), so the decoder targets do not drift. %On BF, training the decoder on ground truth instead of pseudo-labels gains only $+0.5$ Mean MoC (Supp.\ Mat.). 
This result supports the claim that DELTA does not require near-perfect frame-level alignment to achieve competitive long-term anticipation performance.

 \vspace{-0.5em}
\subsubsection{Effect of progressive training.}
The two-stage schedule is necessary because the future transcript and durations used to train the decoder are derived from the alignment module. Enabling all objectives from initialization exposes the decoder to nearly arbitrary early targets and reduces Mean MoC from approximately $29$ to $11$. Stabilizing alignment before joint TAS--DLTA optimization acts as an automatic curriculum, without changing the inference procedure.

 \vspace{-0.5em}
\subsubsection{Contribution beyond alignment.}
Training with pseudo-labels only (i.e., without CTC and cross-modal attention) costs $2.8$ Mean and $4.0$ Top-1 MoC on BF, and still $1.4$ / $1.8$ when the decoder is trained with ground-truth labels. On 50S, a decoupled baseline, ATBA pseudo-labels followed by a standard anticipator, is worse than DELTA in all eight settings, and removing the segmentation branch lowers Mean MoC from $22.2$ to $13.0$ even with ground-truth targets (results in Supp.\ Mat.)
% [REMOVED] Training with pseudo-labels only (i.e., without CTC and crossmodal attention) leads to a clear drop by $~2.5$ Mean MoC and $~4$ Top-1 MoC.
This shows that performance does not stem solely from the alignment backbone. The addition of CTC and multimodal cross-attention provides complementary supervision by enforcing global sequence consistency and cross-modal grounding, yielding consistent improvements.

% \vspace{-0.5em}
 %\subsubsection{Dense + Weak Synergy.}
 %Adding our transcript objectives to ActFusion, a fully supervised model, increases average MoC on BF from $28.45$ to $30.15$ \textcolor{red}{(6 of 8 settings improve; table in the supp.\ mat.)}, suggesting that transcripts provide procedural structure that complements frame-level annotations.

%\input{tables/actfusion}
%To evaluate whether our transcript-only supervision offers value beyond weakly supervised settings, we integrate our loss objectives into ActFusion, a fully supervised model that relies on frame-level annotations. On the Breakfast dataset, adding our transcript supervision increases average MoC from 28.45 to 30.15 (+1.70 points). This improvement demonstrates that weak transcript supervision provides high-level procedural structure that frame-level annotations miss, confirming that our objectives are not only architecture-agnostic, but also open the door to hybrid supervision regimes combining weak text and dense visual annotations.

\vspace{-0.5em}
\subsection{Qualitative Results}
\begin{figure}[t] 

\centering  
    \includegraphics[width=1.05\linewidth]{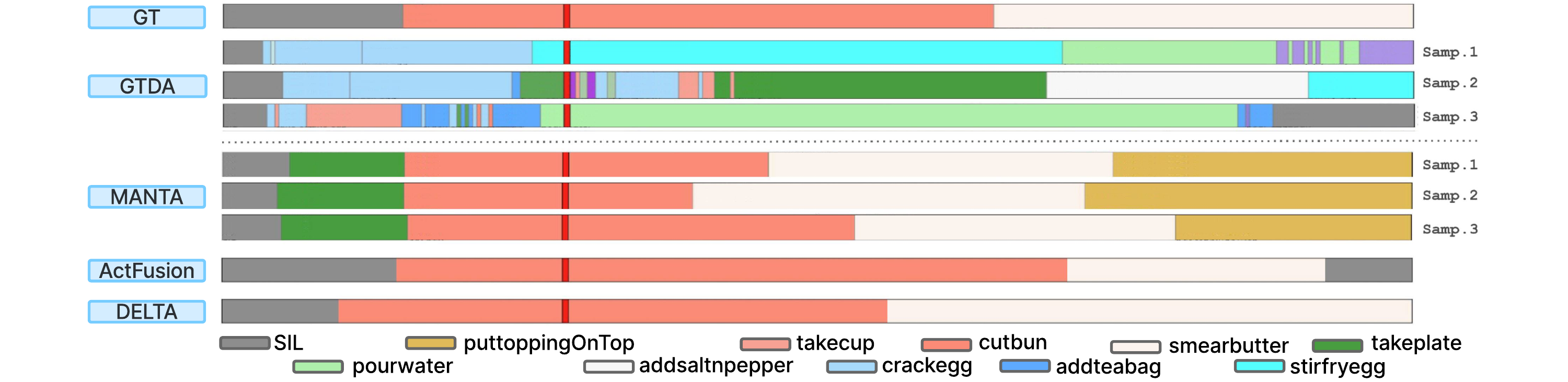}  
 
    \caption{ \textbf{Qualitative results.} Deterministic (\cite{gong2024lta}, ours) vs.\ stochastic (\cite{zatsarynna2025lta, zatsarynna2024lta}) fully supervised methods. Each row is one method (GT on top); colors denote actions, and the red line marks the observation point, with segmentation on its left and anticipation on its right. }%An enlarged version with an action legend is in the Supp.\ Mat.}
    %\vspace{-1.5em}
    \label{fig:qualitative}
\end{figure}

Figure~\ref{fig:qualitative} compares DELTA with the fully supervised ActFusion~\cite{gong2024lta} (deterministic) and GTDA~\cite{zatsarynna2024lta}, MANTA~\cite{zatsarynna2025lta} (stochastic) methods. DELTA recovers the ground-truth action order; its errors are boundary and duration drift, which also appear in all supervised methods, so exact duration prediction remains an open problem of DLTA rather than an artifact of transcript supervision.
%\subsubsection{Qualitative Results.}

\section{Conclusion}
\label{sec:conclusion}

DELTA formulates temporal alignment not as given supervision but as an integral component of anticipation, learned jointly with segmentation and forecasting in a shared encoder. Using weak alignment, sequence-level consistency, and semantic grounding, DELTA learns long-horizon forecasts that are robust to noisy pseudo-boundaries.

DELTA establishes the first transcript-only baseline for DLTA, reaching an average accuracy comparable to fully supervised methods on BF, while a gap remains on 50S and EGTEA. Beyond reducing annotation cost, transcripts shift supervision from frame frequency to procedural order, which, together with training-time video context, improves anticipation of infrequent actions on EGTEA. DELTA therefore introduces a novel supervisory signal for dense anticipation, alternative to and even complementary to the dense frame-level labels on which current methods rely. %DELTA therefore demonstrates that dense anticipation does not require dense supervision: procedural transcripts provide sufficient structure to learn scalable, language-informed, long-horizon forecasts. %Furthermore, integrating transcript supervision into a frame-supervised method improves its average performance, suggesting that procedural text provides complementary signals even when dense annotations are available.
\section*{Acknowledgments}
This work was supported by grant \small{PRE2020-094714} and the project \small{PID2023-151351NB-I00}, funded by Ministerio de Ciencia e Innovación (MCIN)/ Agencia Estatal de Investigación (AEI) /10.13039/501100011033, by the European Social Fund (ESF) Investing in your future and by \textit{ERDF, UE}.
\appendix
\label{sec:reference_examples}

%%BIBENTRY-END:c:23%%

%\section*{Acknowledgments}
%AAAI is especially grateful to Peter Patel Schneider for his work in implementing the original aaai.sty file, liberally using the ideas of other style hackers, including Barbara Beeton. We also acknowledge with thanks the work of George Ferguson for his guide to using the style and BibTeX files --- which has been incorporated into this document --- and Hans Guesgen, who provided several timely modifications, as well as the many others who have, from time to time, sent in suggestions on improvements to the AAAI style. We are especially grateful to Francisco Cruz, Marc Pujol-Gonzalez, and Mico Loretan for the improvements to the Bib\TeX{} and \LaTeX{} files made in 2020.

%The preparation of the \LaTeX{} and Bib\TeX{} files that implement these instructions was supported by Schlumberger Palo Alto Research, AT\&T Bell Laboratories, Morgan Kaufmann Publishers, The Live Oak Press, LLC, and AAAI Press. Bibliography style changes were added by Sunil Issar. \verb+\+pubnote was added by J. Scott Penberthy. George Ferguson added support for printing the AAAI copyright slug. Additional changes to aaai2027.sty and aaai2027.bst have been made by Francisco Cruz, Marc Pujol-Gonzalez, and Mico Loretan.

%\bigskip
%\noindent Thank you for reading these instructions carefully. We look forward to receiving your electronic files!

\bibliography{aaai2027}

\appendix
\twocolumn[{%
  \centering
  {\LARGE\bf DELTA: Dense Long-Term Action Anticipation\\ from Procedural Transcripts\par}
  \vspace{0.4em}
  {\Large Supplementary Material\par}
  \vspace{1.5em}
}]
\section{Inference}
\label{sec:inference_supp}
\begin{figure}[t]
\centering
\includegraphics[width=\linewidth]{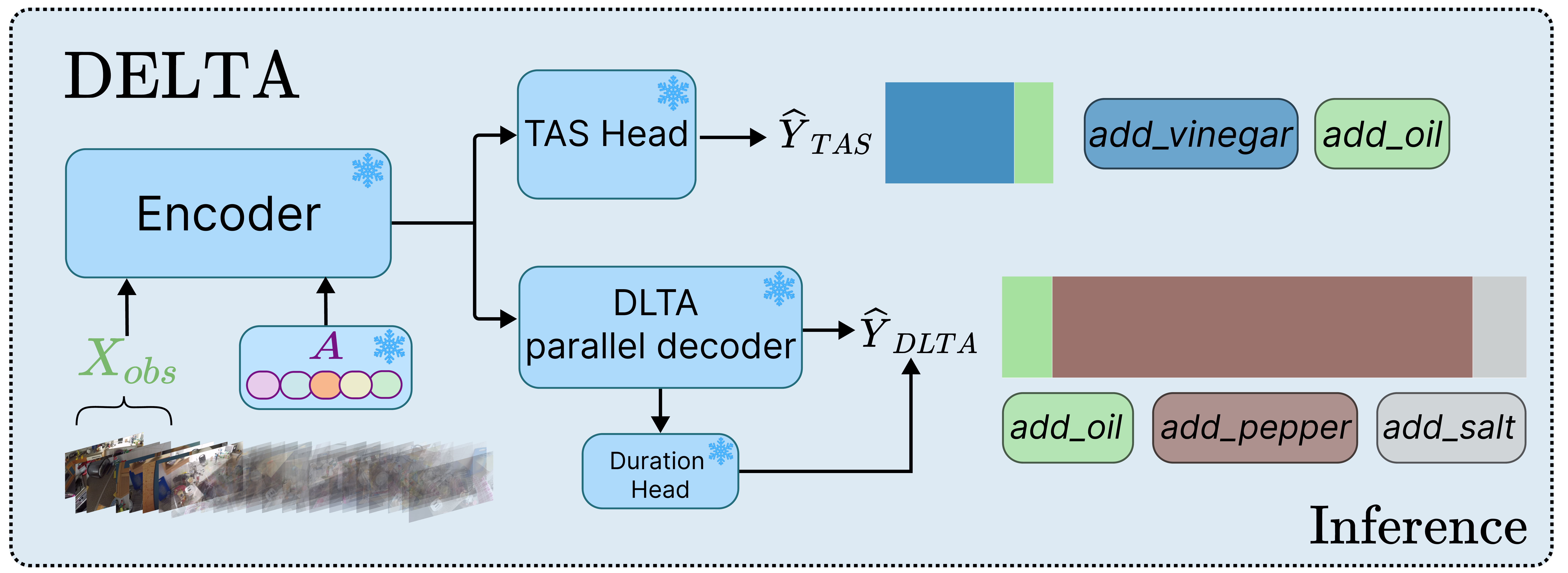} 
\caption{\textbf{Inference.} Given only $[A\parallel X_\text{obs}]$, the shared encoder feeds the segmentation head, which outputs $\hat{Y}_\text{TAS}$ over the observed interval, and the anticipation decoder with its CRF and duration head, which outputs the future action sequence and durations expanded into $\hat{Y}_\text{DLTA}$. The transcript, full video, alignment module, and pseudo-labels are used only during training.}
\label{fig:inference}
\end{figure}

At test time, the transcript, the full video, the alignment module, and the pseudo-labels are all discarded; the model receives only the class tokens and the observed prefix, $[A\parallel X_\text{obs}]$. Figure~\ref{fig:inference} traces the resulting single forward pass.

The shared encoder produces the frame representations $\tilde{X}_\text{obs}$ and, unchanged from training, the frame posteriors $P\in[0,1]^{T_\text{obs}\times|\mathcal{C}|}$. The segmentation of the observed interval is read directly,
\begin{equation}
\hat{Y}_\text{TAS}=\big[\hat y_1,\dots,\hat y_{T_\text{obs}}\big],
\qquad
\hat y_t=\arg\max_{c\in\mathcal{C}}P_{t,c}.
\end{equation}
The anticipation decoder attends to $\tilde{X}_\text{obs}$ with the segment queries and, together with the CRF, produces an ordered future action sequence terminated by \texttt{<EOS>}, so its length $\hat N$ is predicted rather than fixed. The duration head assigns each predicted action a relative length; durations are normalized over the predicted segments and expanded over the unobserved length by allocating $\lfloor \hat d_i\,(T-T_\text{obs})\rceil$ frames per action; the first $T_\text{pred}$ frames form the dense forecast $\hat{Y}_\text{DLTA}$.% CAMERA-READY TODO(authors): verify against the code (main paper says the same).
The transcript-derived components (temporal alignment, cross-modal grounding, and the CTC constraint) shape the shared representation during training but are absent here: at inference, the decoder consumes the visual stream alone.
 
\paragraph{Deterministic CRF decoding.}
The CRF can return several future hypotheses. Retaining the first ($k{=}0$) implicitly assumes the returned set is sorted by probability, which does not hold in practice: the set may mix high- and low-probability sequences in arbitrary order. For determinism and reproducibility we generate $K{=}25$ candidates, score each by its full CRF objective (emissions plus transition potentials), and keep the most probable. Reported deterministic metrics thus reflect the model's own highest-probability prediction, without oracle selection.

\begin{table*}[t] 
\footnotesize
\centering
     
   \resizebox{1.7\columnwidth}{!}{%
    \begin{tabular}{l l l cccc cccc c}
    \toprule
    \multirow{2}{*}{DELTA}&\multirow{2}{*}{MoC} & \multirow{2}{*}{Varying}  &
    \multicolumn{4}{c}{Obs 20\%} & 
    \multicolumn{4}{c}{Obs 30\%} & 
    \multirow{2}{*}{Avg.} \\
    \cmidrule(lr){4-7} \cmidrule(lr){8-11}
    &  & & 10\% & 20\% & 30\% & 50\% & 10\% & 20\% & 30\% & 50\% & \\
    \midrule
    \multirow{8}{*}{$\gamma_1$}  &\multirow{4}{*}{Mean} 
     & $0.2$  & 20.9 & 18.7 & 17.2 & 15.9 & 24.2 & 21.8 & 20.0 & 19.5 & 19.8 \\
    && $0.4$  & 26.1 & 23.0 & 21.4 & 19.3 & 38.8 & 34.2 & 30.9 & 27.6 & 27.7 \\
    & & \cellcolor{gray!10}$0.6$  & \cellcolor{gray!10}28.9 &\cellcolor{gray!10}25.6&\cellcolor{gray!10}24.6&\cellcolor{gray!10}21.8&\cellcolor{gray!10}38.4&\cellcolor{gray!10}35.1&\cellcolor{gray!10}31.9&\cellcolor{gray!10}28.7 &\cellcolor{gray!10}\textbf{29.4}\\
    && $0.8$   & 25.9 & 23.7 & 22.7 & 20.4 & 38.6 & 34.7 & 30.9 & 28.3 & \underline{28.1} \\
    && $1.0$    & 25.6 & 23.5 & 22.5 & 19.9 & 38.2 & 34.2 & 30.4 & 27.3 & 27.7 \\
    \cmidrule(lr){2-12}  
    & \multirow{4}{*}{Top-1} 
    & $0.2$  & 30.0 & 26.3 & 24.3 & 23.4 & 31.7 & 28.4 & 26.2 & 28.6 & 27.4 \\
    && $0.4$   & 36.4 & 32.0 & 30.4 & 30.3 & 47.4 & 41.7 & 38.4 & 38.4 & \underline{36.9} \\
    & & \cellcolor{gray!10}$0.6$&  \cellcolor{gray!10} 37.2 & \cellcolor{gray!10}32.9  & \cellcolor{gray!10}31.7 & \cellcolor{gray!10}30.5& \cellcolor{gray!10}45.7 & \cellcolor{gray!10}41.9  &\cellcolor{gray!10}39.1 & \cellcolor{gray!10}38.3 &\cellcolor{gray!10}\textbf{37.2}\\
    && $0.8$  & 34.4 & 31.4 & 30.2 & 29.5 & 45.3 & 40.6 & 37.5 & 37.9 & 35.9 \\
    && $1.0$   & 34.8 & 32.2 & 31.1 & 29.0 & 45.1 & 40.6 & 37.4 & 36.2 & 35.8 \\
    \midrule
    %%%%%%%%%%%%%%%%%%%%%  GAMMA 2  %%%%%%%%%%%%%%%%%%%%%
    \multirow{8}{*}{$\gamma_2$}  &\multirow{4}{*}{Mean} 
    & $0.001$  & 25.4 & 23.2 & 21.8 & 19.7 & 37.2 & 33.7 & 30.6 & 27.8 & 27.4 \\
    && $0.005$   & 27.3 & 24.3 & 22.5 & 20.5 & 38.5 & 34.6 & 31.0 & 27.8 & \underline{28.3}\\
    & & \cellcolor{gray!10}$0.01$ & \cellcolor{gray!10}28.9 &\cellcolor{gray!10}25.6&\cellcolor{gray!10}24.6&\cellcolor{gray!10}21.8&\cellcolor{gray!10}38.4&\cellcolor{gray!10}35.1&\cellcolor{gray!10}31.9&\cellcolor{gray!10}28.7 &\cellcolor{gray!10}\textbf{29.4}\\
    && $0.05$   & 22.5 & 19.8 & 18.3 & 15.8 & 31.0 & 27.6 & 25.1 & 21.8 & 22.7 \\
    && $0.1$     & 19.9 & 17.3 & 16.0 & 13.9 & 24.9 & 22.1 & 20.2 & 18.5 & 19.1 \\
    \cmidrule(lr){2-12}  
     &\multirow{4}{*}{Top-1} 
    & $0.001$  & 34.4 & 31.0 & 29.8 & 29.6 & 45.5 & 41.1 & 38.6 & 39.1 & 36.1 \\
    && $0.005$  & 37.4 & 33.5 & 31.9 & 31.0 & 47.7 & 42.6 & 39.4 & 38.8 & \underline{37.8} \\
& & \cellcolor{gray!10}$0.01$ &  \cellcolor{gray!10}37.2 & \cellcolor{gray!10}32.9  & \cellcolor{gray!10}31.7 &\cellcolor{gray!10} 30.5& \cellcolor{gray!10}45.7 & \cellcolor{gray!10}41.9  &\cellcolor{gray!10}39.1 & \cellcolor{gray!10}38.3 &\cellcolor{gray!10}37.2\\
    && $0.05$   & 40.3 & 34.4 & 32.0 & 28.3 & 46.4 & 41.1 & 37.4 & 35.7 & 36.9 \\
    && $0.1$   & 42.1 & 35.6 & 32.5 & 29.1 & 51.1 & 44.2 & 39.5 & 37.8 & \textbf{39.0} \\
    \midrule
    %%%%%%%%%%%%%%%%%%%%%  GAMMA 3  %%%%%%%%%%%%%%%%%%%%%
    \multirow{8}{*}{$\gamma_3$}  &\multirow{3}{*}{Mean} 
    & $0.6$   & 26.8 & 23.7 & 21.9 & 20.3 & 38.5 & 34.2 & 30.8 & 27.8 & 28.0 \\
    && $0.8$    & 26.9 & 24.2 & 22.9 & 20.6 & 40.1 & 36.1 & 32.6 & 28.8 &\underline{29.0} \\
    & & \cellcolor{gray!10}$1.0$  & \cellcolor{gray!10}28.9 &\cellcolor{gray!10}25.6&\cellcolor{gray!10}24.6&\cellcolor{gray!10}21.8&\cellcolor{gray!10}38.4& \cellcolor{gray!10}35.1&\cellcolor{gray!10}31.9& \cellcolor{gray!10}28.7 &\cellcolor{gray!10}\textbf{29.4}\\
    && $1.2$    & 27.7 & 24.9 & 23.3 & 20.6 & 39.6 & 35.6 & 32.0 & 28.6 & \underline{29.0}\\
    \cmidrule(lr){2-12}  
     &\multirow{3}{*}{Top-1} 
    & $0.6$   & 35.4 & 31.4 & 29.5 & 29.7 & 46.4 & 41.0 & 37.6 & 37.3 & 36.0 \\
    & & $0.8$   & 36.7 & 33.0 & 32.1 & 30.8 & 48.6 & 43.9 & 40.7 & 39.9 & \textbf{38.2} \\    
    & & \cellcolor{gray!10} $1.0$ &\cellcolor{gray!10} 37.2 &\cellcolor{gray!10} 32.9  & \cellcolor{gray!10}31.7 & \cellcolor{gray!10}30.5& \cellcolor{gray!10}45.7 & \cellcolor{gray!10}41.9  &\cellcolor{gray!10}39.1 & \cellcolor{gray!10}38.3 &\cellcolor{gray!10}\underline{37.2}\\
    && $1.2$   & 35.7 & 32.0 & 30.6 & 29.7 & 46.1 & 41.8 & 39.0 & 39.0 & 36.7 \\
    \bottomrule
    \end{tabular}}
    
\caption{Sensitivity analysis for each $\gamma_{1-3}$ on the Breakfast dataset~\citep{breakfastDataset}.}
\label{tab:analysis}
\end{table*}

\section{Stochastic Evaluation Protocol}
\label{sec:stochastic_supp}
 
Following prior stochastic anticipation work (Zatsarynna et al. 2025), we also report a sampling protocol: for each observed clip we draw $S{=}25$ predictions and report
\begin{itemize}
\item \textbf{Mean MoC}: the MoC accuracy averaged over the $S$ samples, measuring how consistently plausible the sampled futures are;
\item \textbf{Top-1 MoC}: the MoC of the single best-matching sample among the $S$, measuring the best-case accuracy the model can reach.
\end{itemize}
Mean MoC captures the quality of the distribution over futures and Top-1 MoC its coverage of the ground truth. Because dense long-term anticipation is inherently multi-modal, both are informative: a low Mean with a high Top-1 indicates a diverse set containing a correct future, while a high Mean indicates that most sampled futures are individually accurate.
 
% ==============================================================
\section{Sensitivity Analysis}
\label{sec:sensitivity_supp}
 
The objective is governed by three group weights: $\gamma_1$ on the alignment losses, $\gamma_2$ on the segmentation (CTC) loss, and $\gamma_3$ on the anticipation losses. Table~\ref{tab:analysis} varies each in turn on Breakfast; shaded rows are the configuration used in all other experiments.
 
Performance is stable across a broad range of each $\gamma_i$, with clear degradation only at extreme settings ($\gamma_1{=}0.2$, $\gamma_2{\ge}0.05$), indicating that DELTA is not sensitive to their precise values. Within the stable region, we select the configuration with the best trade-off between Mean and Top-1 MoC. Reporting both metrics makes the trade-off explicit: some settings raise Top-1 while collapsing Mean - $\gamma_2{=}0.1$ reaches $39.0$ Top-1 but only $19.1$ Mean - and are therefore rejected in favour of the shaded choices, which keep Mean high without sacrificing Top-1.

\section{Stochastic Results per Setting}
\label{sec:stoch_full_supp}
Table~\ref{tab:stoch_full} gives the per-setting values behind the averages of the stochastic table in the main paper. Baseline values are taken from~\cite{wasim2025} (Tab.~1); all methods use $S{=}25$ samples. DELTA's samples are the $25$ best CRF sequences, which are less diverse than diffusion or state-space samples; this explains its competitive Mean but much lower Top-1 MoC.

\begin{table*}[t]
\centering\small
\setlength{\tabcolsep}{4pt}
\begin{tabular}{l l l cccc cccc c}
\toprule
\multirow{2}{*}{Dataset} & \multirow{2}{*}{Metric} & \multirow{2}{*}{Method} &
\multicolumn{4}{c}{Obs 20\%} & \multicolumn{4}{c}{Obs 30\%} & \multirow{2}{*}{Avg.} \\
\cmidrule(lr){4-7}\cmidrule(lr){8-11}
& & & 10\% & 20\% & 30\% & 50\% & 10\% & 20\% & 30\% & 50\% & \\
\midrule
\multirow{8}{*}{BF} & \multirow{4}{*}{Mean}
  & GTDA   & 24.0 & 22.0 & 21.4 & 20.6 & 29.1 & 26.8 & 25.3 & 24.2 & 24.18 \\
& & MANTA  & 27.7 & 25.3 & 24.6 & 23.8 & 34.2 & 30.9 & 29.1 & 27.7 & 27.91 \\
& & MixANT & 29.6 & 26.3 & 25.9 & 25.0 & 36.2 & 32.8 & 31.2 & 28.7 & 29.46 \\
& & DELTA  & 28.9 & 25.6 & 24.6 & 21.8 & 38.4 & 35.1 & 31.9 & 28.7 & 29.37 \\
\cmidrule(lr){2-12}
& \multirow{4}{*}{Top-1}
  & GTDA   & 51.2 & 47.3 & 45.6 & 45.0 & 54.0 & 50.4 & 49.6 & 47.8 & 48.86 \\
& & MANTA  & 55.5 & 51.0 & 47.9 & 46.9 & 59.6 & 55.0 & 53.7 & 51.9 & 52.69 \\
& & MixANT & 57.1 & 52.0 & 49.1 & 48.4 & 60.7 & 56.3 & 55.5 & 53.5 & 54.08 \\
& & DELTA  & 37.2 & 32.9 & 31.7 & 30.5 & 45.7 & 41.9 & 39.1 & 38.3 & 37.15 \\
\midrule
\multirow{8}{*}{50S} & \multirow{4}{*}{Mean}
  & GTDA   & 28.3 & 22.1 & 17.8 & 11.7 & 29.9 & 18.5 & 14.2 & 10.6 & 19.14 \\
& & MANTA  & 28.6 & 22.8 & 19.5 & 13.6 & 31.3 & 21.9 & 17.6 & 13.0 & 21.04 \\
& & MixANT & 30.3 & 25.0 & 20.9 & 15.2 & 33.4 & 23.7 & 19.7 & 14.6 & 22.85 \\
& & DELTA  & 26.0& 17.7 & 15.0 & 14.9 & 25.9 & 22.2 & 17.6 & 13.7 & 19.11\\
\cmidrule(lr){2-12}
& \multirow{4}{*}{Top-1}
  & GTDA   & 69.6 & 55.8 & 45.2 & 28.1 & 66.2 & 44.9 & 39.2 & 31.0 & 47.50 \\
& & MANTA  & 68.3 & 51.5 & 41.7 & 31.3 & 71.7 & 53.3 & 43.8 & 31.1 & 49.09 \\
& & MixANT & 71.5 & 56.9 & 46.5 & 35.0 & 72.9 & 54.6 & 44.9 & 32.4 & 51.84 \\
& & DELTA  & 33.8 & 27.9 & 25.0 & 22.2 & 34.5 & 33.3 & 29.4 & 22.2 & 28.51 \\
\bottomrule
\end{tabular}
\caption{Stochastic protocol ($S{=}25$), MoC per setting. GTDA~\cite{zatsarynna2024lta}, MANTA~\cite{zatsarynna2025lta} and MixANT~\cite{wasim2025} use frame-level labels; DELTA uses transcripts only.}
\label{tab:stoch_full}
\end{table*}

\section{Dense + Weak Synergy}
\label{sec:synergy_supp}

\begin{table}[t]
\centering

\resizebox{\linewidth}{!}{%

\begin{tabular}{lccccccccc}
\toprule
\multirow{2}{*}{Method}
& \multicolumn{4}{c}{Obs. 20\%}
& \multicolumn{4}{c}{Obs. 30\%}
& \multirow{2}{*}{Avg.} \\
\cmidrule(lr){2-5}
\cmidrule(lr){6-9}
& 10\% & 20\% & 30\% & 50\%
& 10\% & 20\% & 30\% & 50\% & \\
\midrule

%\multicolumn{10}{l}{\textit{Transfer to ActFusion}} \\

ActFusion
& 28.25 & 25.52 & 24.66 & 23.25
& 35.79 & 31.76 & 29.64 & 28.78
& 28.45 \\

\rowcolor{gray!12}
ActFusion (+ $\Delta$)
& 29.16 & 28.82 & 29.21 & 27.27
& 32.87 & 33.86 & 31.33 & 28.70
& \textbf{30.15}\\

%\midrule

%\multicolumn{10}{l}{\textit{Alternative temporal alignment}} \\

%\rowcolor{gray!12}DnDLTA& 28.92 & 25.63 & 24.61 & 21.80& 38.38 & 35.06 & 31.89 & 28.67& %\textbf{29.37} \\

% with CDFL~\cite{cdfl}& 7.87 & 5.95 & 5.19 & 5.16& 4.75 & 4.59 & 3.54 & 4.94& 5.25 \\

%DnDLTA with Drop-DTW~\cite{dropdtw}& 8.40 & 6.00 & 5.25 & 5.18& 4.77 & 4.61 & 3.57 & 4.97& 5.34 \\

\bottomrule
\end{tabular}}
\caption{\textbf{Dense + Weak synergy on BF.} ActFusion trained with frame labels, without and with DELTA's transcript objectives ($+\Delta$).}
\label{tab:actfusion_ablation}
\vspace{-1em}
\end{table}

To evaluate whether our transcript-only supervision offers value beyond weakly supervised settings, we integrate in Table~\ref{tab:actfusion_ablation} our loss objectives into ActFusion, a fully supervised model that relies on frame-level annotations. On the Breakfast dataset, adding our transcript supervision increases average MoC from 28.45 to 30.15 (+1.70 points). This improvement demonstrates that weak transcript supervision provides high-level procedural structure that frame-level annotations miss, confirming that our objectives are not only architecture-agnostic, but also open the door to hybrid supervision regimes combining weak text and dense visual annotations.
% ==============================================================
\section{Loss Details}
\label{sec:lossdetails}
 
We give the exact form of each term. Let $\tilde{X}\in\mathbb{R}^{T\times d}$ be the encoded frames, $A\in\mathbb{R}^{|\mathcal{C}|\times d}$ the encoded class tokens, $P=\mathrm{softmax}(W\tilde{X})\in[0,1]^{T\times|\mathcal{C}|}$ the frame posteriors, and $s=\mathrm{diag}(A W^{\top})\in\mathbb{R}^{|\mathcal{C}|}$ the per-class video-level scores.
 
\subsection{Alignment Losses}
We follow the alignment surrogate of ATBA. A class-agnostic detector proposes candidate boundaries; dynamic programming selects the $N-1$ transitions best matching the transcript $\mathcal{T}$, inducing pseudo-labels $Y^{*}=[y^{*}_1,\dots,y^{*}_{T}]$. Three terms operate on them.
 
\paragraph{Frame-wise cross-entropy.} Supervises the frame posteriors with the pseudo-labels,
\begin{equation}
\mathcal{L}_\text{frame}=-\frac{1}{T}\sum_{t=1}^{T}\log P_{t,\,y^{*}_t}.
\end{equation}
 
\paragraph{Video-level classification.} Mitigates pseudo-label noise by supervising only class presence, which is invariant to boundary placement. With $v_c=\mathbb{1}[c\in\mathcal{T}]$,
\begin{equation}
\mathcal{L}_\text{vid}=-\frac{1}{|\mathcal{C}|}\sum_{c=1}^{|\mathcal{C}|}\Big[v_c\log\sigma(s_c)+(1-v_c)\log\big(1-\sigma(s_c)\big)\Big].
\end{equation}
 
\paragraph{Global--local contrast.} Ties each class token to the visual evidence of its action. Let $\mu_c$ be the mean encoder feature over the frames with $y^{*}_t=c$, $\mathcal{C}_\mathcal{T}$ the actions in the transcript, $\langle\cdot,\cdot\rangle$ cosine similarity and $\tau$ a temperature,
\begin{equation}
\mathcal{L}_\text{glc}=-\frac{1}{|\mathcal{C}_\mathcal{T}|}\sum_{c\in\mathcal{C}_\mathcal{T}}
\log\frac{\exp\!\big(\langle\mu_c,A_c\rangle/\tau\big)}{\sum_{c'=1}^{|\mathcal{C}|}\exp\!\big(\langle\mu_c,A_{c'}\rangle/\tau\big)}.
\end{equation}
The alignment group is $\mathcal{L}_\text{A}=\gamma_1\big(\beta_1\mathcal{L}_\text{frame}+\beta_2\mathcal{L}_\text{vid}+\beta_3\mathcal{L}_\text{glc}\big)$ with $\beta_1=\beta_2=1$ and $\beta_3=0.1$.
 
\subsection{Anticipation Losses}
The decoder emits, per query, action logits and a raw duration. Its supervision follows TCCA.
 
\paragraph{CRF sequence loss.} A linear-chain CRF with transition matrix $\Phi$ scores the query sequence and is trained by the negative log-likelihood of the pseudo future transcript $\mathcal{T}^{*}=\mathcal{B}(Y^{*}_\text{pred})$,
\begin{align}
\mathcal{L}_\text{crf}=\log\!\sum_{c'}e^{s(u,c')}-s(u,\mathcal{T}^{*}),
\\
s(u,c)=\sum_n u_{n,c_n}+\sum_n \Phi_{c_n,c_{n+1}}.
\end{align}
 
\paragraph{Bi-directional action-context regularization (BACR).} Two auxiliary heads predict the neighbours of each query; KL terms align them with the main prediction,
\begin{equation}
\mathcal{L}_\text{next}=D_{\mathrm{KL}}\big(u^{\text{nxt}}_n\,\|\,u_{n+1}\big),
\qquad
\mathcal{L}_\text{prev}=D_{\mathrm{KL}}\big(u^{\text{prv}}_n\,\|\,u_{n-1}\big),
\end{equation}
reducing label jitter and improving transition coherence. The sequence terms sum to $\mathcal{L}_\text{seq}=\mathcal{L}_\text{crf}+\mathcal{L}_\text{next}+\mathcal{L}_\text{prev}$, with the first query anchored to the posterior at the last observed frame.

%\paragraph{Duration loss.} No ground-truth durations exist. The target durations $d^{*}_i$ are the relative segment lengths read from the future pseudo-labels: collapsing $Y^{*}_\text{pred}$ gives $\mathcal{T}^{*}$, and each entry's frame count divided by $T-T_\text{obs}$ gives $d^{*}_i$, with $\sum_i d^{*}_i=1$. The duration head outputs a raw value $r_i$ per query, normalized over the valid queries $\mathcal{V}=\{i:\mathcal{T}^{*}_i\neq\text{pad}\}$,
%\begin{equation}
%\hat d_i=\frac{\exp(r_i)}{\sum_{j\in\mathcal{V}}\exp(r_j)},
%\qquad
%\mathcal{L}_\text{dur}=\frac{1}{|\mathcal{V}|}\sum_{i\in\mathcal{V}}\big(\hat d_i-d^{*}_i\big)^{2}.
%\end{equation}
The anticipation group is $\mathcal{L}_\text{DLTA}=\mathcal{L}_\text{seq}+\gamma_3\mathcal{L}_\text{dur}$. On the multi-label benchmark (EGTEA Gaze+), where the future is an unordered set, $\mathcal{L}_\text{dur}$ is replaced by a binary cross-entropy on the predicted next-action matrix.
'''
% ==============================================================
\section{Implementation and Hyperparameters}
\label{sec:hyperparams_supp}

The encoder uses 4 layers, hidden dimension 128 and 4 heads on BF, and 8 layers, hidden dimension 512 and 4 heads on 50S; EGTEA Gaze+ follows the 50S configuration. Action names are embedded with a frozen DistilBERT~\cite{sanh2019}, and the CRF follows~\cite{mate2024lta}.

We train in two stages, because the decoder is trained on targets produced by the alignment. The first trains the alignment objective $\mathcal{L}_\text{A}$ and, following ATBA~\cite{Xu_Weak2024}, is preceded by a short warm-up in which only $\mathcal{L}_\text{vid}$ is active, so that the posteriors feeding the boundary detector are informative before any boundary is trusted. The second stage adds $\mathcal{L}_\text{TAS}$ and $\mathcal{L}_\text{DLTA}$ together and down-weights the alignment branch. The optimizer state and learning-rate schedule are reset between stages. All pseudo-labels are re-estimated at every iteration from the current posteriors. Each term converges within its stage and the pseudo-labels are nearly fixed during the second stage (Sec.~\ref{sec:convergence_supp});  optimizing all terms jointly from scratch is unstable because early pseudo-labels are unreliable (robustness analysis in the main paper). Randomness (data sampling, initialization) is controlled by a fixed seed set once per run.

The anticipation decoder uses hidden dimensions 128 (Breakfast) and 256 (50Salads), with 2 and 3 layers respectively, and $N_q$ segment queries set to 8 (Breakfast) and 20 (50Salads); EGTEA Gaze+ uses the 50Salads configuration. Following (Gong, Kwak, and Cho 2024), the segmentation head processes the full video during training but only the observed fraction at inference. At inference, the CRF is decoded by Viterbi: the deterministic protocol retains the single most probable sequence, while the stochastic protocol (Sec.~\ref{sec:stochastic_supp}, together with the~\cite{abu2019LTA} protocol) retains the $K$ best sequences. Table~\ref{tab:hyperparams} lists the full configuration.
 
\begin{table}[t]
\centering\small
\setlength{\tabcolsep}{10pt}
\begin{tabular}{lcc}
\toprule
\textbf{Hyperparameter} & \textbf{50Salads / EGTEA} & \textbf{Breakfast} \\
\midrule
Batch size & 4 & 2 \\
Epochs & 100 & 80 \\
Learning rate & $5\!\times\!10^{-3}$ & $1\!\times\!10^{-4}$ \\
Weight decay & $3\!\times\!10^{-4}$ & $5\!\times\!10^{-5}$ \\
Feature dim & 256 & 256 \\
Encoder input dim & 512 & 128 \\
Encoder layers & 8 & 4 \\
Encoder heads & 4 & 4 \\
Decoder layers & 4 & 2 \\
Decoder hidden dim & 256 & 128 \\
Decoder heads & 4 & 8 \\
Decoder queries $N_q$ & 20 & 8 \\
CRF weight & 1.0 & 0.1 \\
Dropout & 0.5 & -- \\
CRF candidates $K$ & 25 & 25 \\
Text encoder & DistilBERT & DistilBERT \\
$\gamma_1$ & 0.6 & 0.6 \\
$\gamma_2$ & 0.01 & 0.01 \\
$\gamma_3$ & 1.0 & 1.0 \\
\bottomrule
\end{tabular}
\caption{Hyperparameter configuration. The action vocabulary size $|\mathcal{C}|$ is dataset-specific (48 for Breakfast, 17 for 50Salads, 106 verb--noun / 19 verbs for EGTEA Gaze+).}
\label{tab:hyperparams}
\end{table}

% ==============================================================
\section{Supervision Statistics and Rare Actions}
\label{sec:rare_supp}

DELTA uses frame-level losses, but its frame labels come from aligning the transcript, so ground-truth frame-frequency statistics are never given to it. Table~\ref{tab:rare} isolates two factors on EGTEA. With the same ground-truth labels, weighting the loss by transcript instead of frame frequencies raises Rare mAP from $42.1$ to $56.7$ (All from $68.2$ to $74.2$): the frequency bias comes from the supervision statistics. Without training-time full-video context, DELTA keeps All and Freq.\ but Rare drops from $60.1$ to $41.1$: the gain comes from transcripts combined with this context. Consistently, on BF, grounding improves pseudo-label accuracy more for rare classes ($+3.6$) than for frequent ones ($+1.9$). These statements refer to EGTEA's multi-label protocol only.

\begin{table}[t]
\centering\small
\setlength{\tabcolsep}{4pt}
\begin{tabular}{lccc}
\toprule
EGTEA, mAP (\%) & All & Freq. & Rare \\
\midrule
DELTA                                & 65.4 & 73.5 & 60.1 \\
\quad w/o full-video context (train) & 65.1 & 74.4 & 41.1 \\
\midrule
\multicolumn{4}{l}{\emph{Same GT frame labels}} \\
Frame-frequency weighting            & 68.2 & 78.3 & 42.1 \\
Transcript-frequency weighting       & 74.2 & 80.9 & 56.7 \\
\bottomrule
\end{tabular}
\caption{Controlled ablations on EGTEA.}
\label{tab:rare}
\end{table}
%\input{ReproducibilityChecklist.tex}
% ==============================================================
\section{Pseudo-Label Quality}
\label{sec:plabel_supp}

The decoder of DELTA is trained on targets derived from the pseudo-labels $Y^{*}$ (future transcript and durations), so their quality, and its stability during training, determine what $\mathcal{L}_\text{DLTA}$ learns. We therefore measure $Y^{*}$ against the ground-truth frame labels. The ground truth is used for this evaluation only and never reaches the model.

\paragraph{First stage: alignment.} During the first stage, only the alignment objective is optimized, and the pseudo-labels improve rapidly. From the end of the warm-up to the end of the stage, pseudo-label MoF rises from $41.7$ to $72.0$ on BF and from $20.7$ to $61.9$ on 50S, and F1@50 from $19.7$ to $52.1$ and from $7.3$ to $43.1$, respectively. The frame-level labels thus become largely correct, and the segments they define increasingly match the ground-truth instances. This is the purpose of the schedule: the anticipation losses are activated only once the targets they depend on are reliable.

\paragraph{Second stage: joint training.} When $\mathcal{L}_\text{TAS}$ and $\mathcal{L}_\text{DLTA}$ are added, the pseudo-labels are still re-estimated at every iteration, but they do not degrade: F1@50 further rises to $55.6$ on BF and $46.9$ on 50S. At the end of training, the pseudo-labels recover $54.5\%$ (BF) and $46.2\%$ (50S) of the action instances at IoU${\ge}0.5$. The CTC and grounding objectives therefore refine the segment boundaries instead of competing with the alignment, and the decoder is trained on nearly fixed targets during this stage (see also Sec.~\ref{sec:convergence_supp}).

\paragraph{Effect on anticipation.} The remaining alignment errors cost little: on BF, replacing the pseudo-labels with ground-truth labels as decoder targets gains only $+0.5$ Mean MoC. The anticipation accuracy of DELTA is therefore not limited by the pseudo-labels on this dataset.

\paragraph{BF vs.\ 50S.} 50S is harder for alignment than BF: it has 40 vs.\ 1{,}460 training videos, ${\sim}20$ vs.\ ${\sim}7$ segments per video, and $2.8\times$ longer videos. Its pseudo-labels are consequently less accurate (end of first stage MoF $61.9$ vs.\ $72.0$), which matches the larger gap of DELTA to full supervision on 50S (avg.\ deterministic MoC vs.\ ActFusion: $20.9$ vs.\ $28.4$, against $29.0$ vs.\ $28.5$ on BF). Weakly supervised segmentation methods show the same trend~\cite{CDFL}.

\begin{table*}[t]
\centering\small
\setlength{\tabcolsep}{4pt}
\begin{tabular}{l l cccc cccc c}
\toprule
\multirow{2}{*}{Metric} & \multirow{2}{*}{Variant} &
\multicolumn{4}{c}{Obs 20\%} & \multicolumn{4}{c}{Obs 30\%} & \multirow{2}{*}{Avg.} \\
\cmidrule(lr){3-6}\cmidrule(lr){7-10}
& & 10\% & 20\% & 30\% & 50\% & 10\% & 20\% & 30\% & 50\% & \\
\midrule
\multirow{6}{*}{Mean}
& DELTA                              & 28.9 & 25.6 & 24.6 & 21.8 & 38.4 & 35.1 & 31.9 & 28.7 & 29.4 \\
& w/o cross-att., CTC                & 25.7 & 23.0 & 20.5 & 18.5 & 37.0 & 33.0 & 29.3 & 25.8 & 26.6 \\
& GT instead of pseudo-labels        & 28.6 & 27.6 & 22.9 & 20.8 & 41.4 & 36.4 & 32.4 & 28.8 & 29.9 \\
& GT, w/o cross-att., CTC            & 27.7 & 24.2 & 22.7 & 20.1 & 37.9 & 35.8 & 31.4 & 28.1 & 28.5 \\
& GT w/o TA module                   & 29.0 & 26.3 & 22.4 & 20.1 & 39.3 & 36.4 & 31.4 & 26.3 & 28.9 \\
& GT w/o TA, cross-att., CTC         & 27.6 & 24.9 & 22.8 & 19.0 & 38.5 & 34.4 & 31.3 & 25.7 & 28.0 \\
\midrule
\multirow{6}{*}{Top-1}
& DELTA                              & 37.2 & 33.0 & 31.7 & 30.5 & 45.7 & 41.9 & 39.1 & 38.3 & 37.2 \\
& w/o cross-att., CTC                & 31.9 & 28.5 & 27.5 & 25.3 & 43.4 & 39.1 & 35.9 & 33.8 & 33.2 \\
& GT instead of pseudo-labels        & 41.9 & 37.5 & 35.3 & 32.6 & 49.3 & 45.2 & 42.6 & 41.1 & 40.7 \\
& GT, w/o cross-att., CTC            & 39.7 & 35.7 & 33.4 & 30.8 & 47.7 & 43.5 & 40.6 & 39.8 & 38.9 \\
& GT w/o TA module                   & 45.6 & 41.5 & 40.5 & 39.3 & 55.5 & 49.6 & 46.3 & 46.2 & 45.6 \\
& GT w/o TA, cross-att., CTC         & 41.4 & 38.0 & 37.5 & 36.9 & 50.6 & 45.9 & 43.0 & 42.7 & 42.0 \\
\bottomrule
\end{tabular}
\caption{Contribution beyond the alignment on BF (stochastic, $S{=}25$). \emph{GT instead of pseudo-labels}: ground-truth labels replace $Y^{*}$ as decoder targets only. \emph{GT w/o TA module}: alignment removed, all branches trained with ground-truth frame labels (fully supervised oracle). Ground truth is never used to train DELTA.}
\label{tab:gt_ablation}
\end{table*}

\begin{figure*}[t]
\centering
\includegraphics[width=\linewidth]{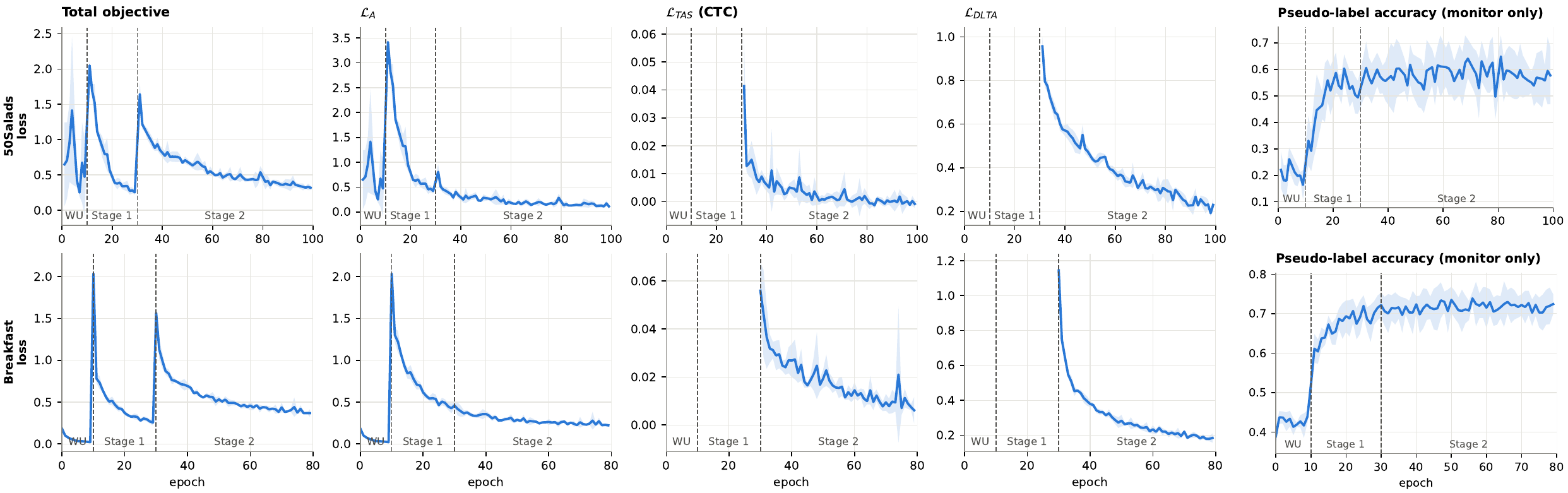}
\caption{Training loss per group (mean\,$\pm$\, std over splits) on 50S (top, 5 splits) and BF (bottom, 4 splits). WU: warm-up ($\mathcal{L}_\text{vid}$); Stage~1: $\mathcal{L}_\text{A}$; Stage~2: $+\mathcal{L}_\text{TAS}$ and $\mathcal{L}_\text{DLTA}$. Last column: pseudo-label frame accuracy, monitored against the ground truth and never used for training.}
\label{fig:conv_groups}
\end{figure*}

\begin{figure*}[t]
\centering
\includegraphics[width=\textwidth]{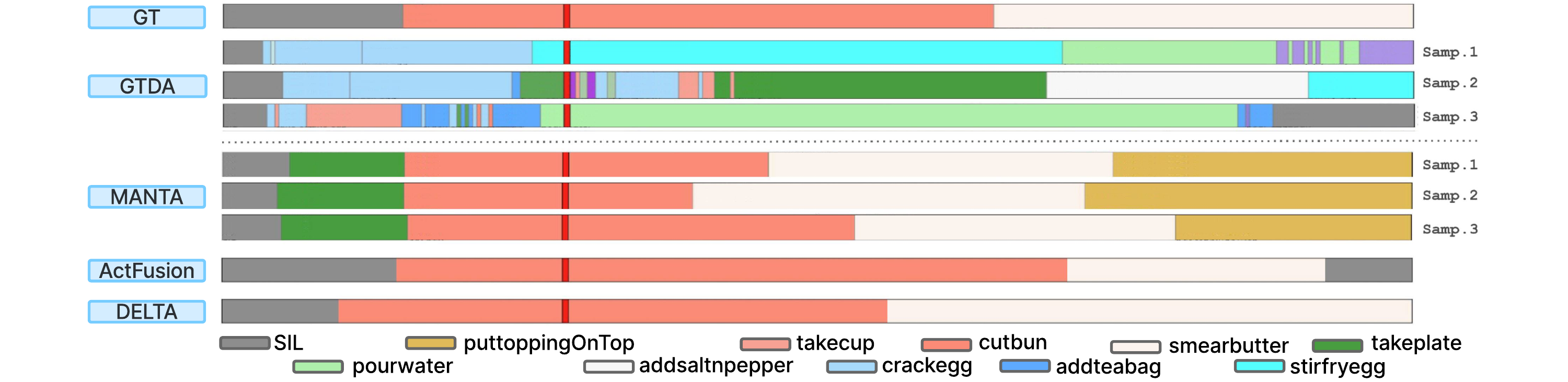}
\caption{\textbf{Qualitative results on BF (enlarged version of the main-paper figure).} Each row is one method: ground truth (GT), the stochastic GTDA~\cite{zatsarynna2024lta} and MANTA~\cite{zatsarynna2025lta} (three samples each), the deterministic ActFusion~\cite{gong2024lta}, all fully supervised, and DELTA, trained from transcripts only. Colors denote actions (legend below) and the red line marks the observation point, with segmentation on its left and anticipation on its right.}
\label{fig:qualitative_large}
\end{figure*}

\section{Contribution Beyond the Alignment}
\label{sec:decoupled_supp}

The alignment follows ATBA~\cite{Xu_Weak2024} and is not claimed as a contribution. Three results show that the gains do not come from ATBA alone. (i) A decoupled baseline, ATBA pseudo-labels followed by a standard anticipator, is worse than DELTA in all eight 50S settings (both observed-only; Mean MoC $17.5$ vs.\ $22.0$, Top-1 $26.8$ vs.\ $30.9$). (ii) On BF (Tab.~\ref{tab:gt_ablation}), removing grounding and CTC costs $2.8$ Mean / $4.0$ Top-1 MoC, and still $1.4$ / $1.8$ with ground-truth decoder targets, while ground-truth targets gain only $0.5$ Mean MoC over pseudo-labels. (iii) Removing the segmentation branch drops 50S Mean MoC from $22.2$ to $13.0$, even with ground-truth targets. WS-DA~\cite{zhang2021ltaweakly}, the only prior weakly supervised DLTA method, still uses observed frame labels; DELTA improves on it from $15.7$ to $40.3$ on BF.

\section{Optimization and Convergence}
\label{sec:convergence_supp}

The terms form three groups weighted by $\gamma_1$-$\gamma_3$: $\mathcal{L}_\text{A}$ (\emph{when}: which action each frame belongs to), $\mathcal{L}_\text{TAS}$ (the transcript order) and $\mathcal{L}_\text{DLTA}$ (\emph{what follows} and for how long). They enter progressively: Stage~1 with warm-up $\mathcal{L}_\text{vid}$ and then the full $\mathcal{L}_\text{A}$, and Stage~2 adding $\mathcal{L}_\text{TAS}$ and $\mathcal{L}_\text{DLTA}$. Figure~\ref{fig:conv_groups} shows the training losses of each group and the pseudo-label accuracy. Within each stage, every term decreases and plateaus (e.g., $\mathcal{L}_\text{crf}$ from $0.68$ to $0.18$ on 50S and from $0.67$ to $0.12$ on BF). $\mathcal{L}_\text{A}$ does not diverge when the later groups are added, the epoch-wise changes of the groups are positively correlated ($r{=}0.33$--$0.75$), and the pseudo-labels are nearly fixed in Stage~2, so the decoder is trained on stable targets. This agrees with the sensitivity analysis (Table~\ref{tab:analysis}).

\begin{table*}[h]
\centering\small
\setlength{\tabcolsep}{4pt}
\begin{tabular}{l ccccc ccc}
\toprule
& \multicolumn{5}{c}{Dataset statistics} & \multicolumn{3}{c}{Estimated annotation time} \\
\cmidrule(lr){2-6}\cmidrule(lr){7-9}
Dataset & Videos & Hours & Avg.\ length & Classes & Segments (per video) & Dense (h) & Transcript (h) & Reduction \\
\midrule
BF    & 1{,}712 & 66.7 & 2.3\,min  & 48  & 11{,}441 (6.7)  & 93.7 & 39.7 & $2.4\times$ \\
50S   & 50      & 5.3  & 6.4\,min  & 17  & ${\sim}$1{,}000 (20) & 8.0  & 0 (script) / 3.2 & $2.5\times$ \\
EGTEA & 86      & 28.0 & 19.5\,min & 106 & 10{,}325 (120)  & 56.7 & 19.7 & $2.9\times$ \\
\bottomrule
\end{tabular}
\caption{Dataset statistics and estimated annotation time. Dense: real-time viewing $+$ 10\,s per boundary. Transcript: viewing at double speed $+$ 2\,s per label. On 50S, the transcript is the recipe script (no cost); the value after the slash is the cost of annotating it manually. BF statistics follow~\cite{breakfastDataset} (segments include background); EGTEA counts annotated action instances (106 classes) over 86 sessions.}
\label{tab:annotcost}
\end{table*}

\input\begin{figure}[h]
\centering

\begin{minipage}{\linewidth} 
    %\centering
    \hspace*{-3em}
    \includegraphics[width=1.2\linewidth]{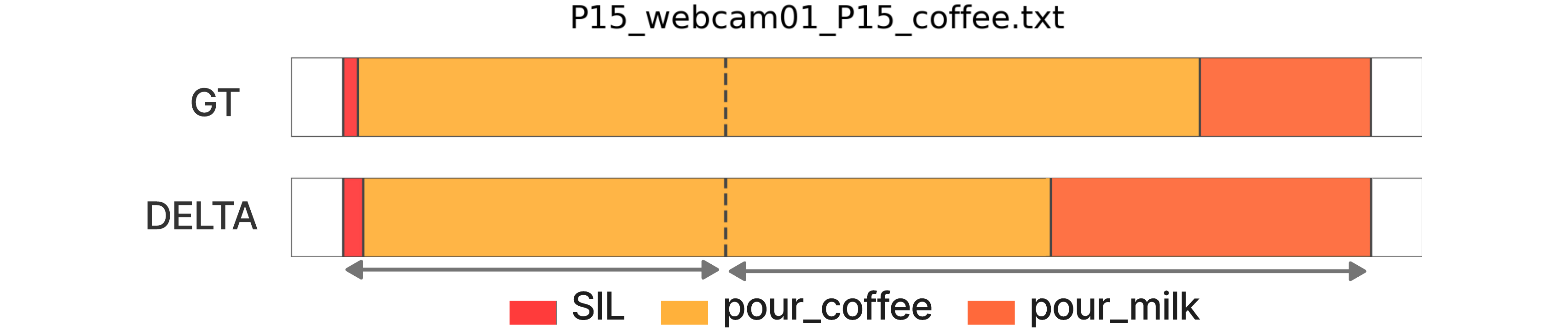}
\caption{Qualitative results on Breakfast datasets.}
\label{fig:supp_1}
\end{minipage}\hfill
\begin{minipage}{\linewidth} 
    %\centering
    \hspace*{-3em} 
    \includegraphics[width=1.2\linewidth]{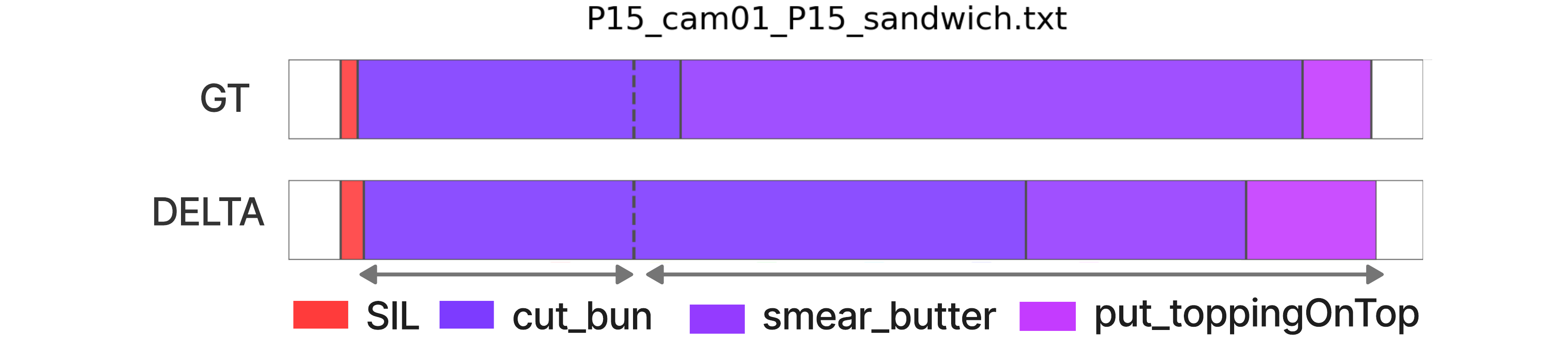}
\caption{Qualitative results on Breakfast dataset.}
\label{fig:supp_2}
\end{minipage}
\label{fig:qualitative_supp}
\end{figure}

%\input{figures/img/fig_samples}
% ==============================================================
\section{Additional Qualitative Results}
\label{sec:qualitative}
 
Figures \ref{fig:supp_1} and \ref{fig:supp_2} provide additional examples of BF. In each timeline, the region before the dashed line corresponds to segmentation of the observed interval, $\hat{Y}_\text{TAS}$, while the region after it shows the dense anticipation, $\hat{Y}_\text{DLTA}$. DELTA generally recovers coherent observed-action segments and extends them into plausible future sequences. Action order is often preserved even when temporal boundaries drift, whereas duration errors become more pronounced farther into the prediction horizon. This behavior is consistent with the ablation results in the main paper, which identify duration estimation as the more challenging component.

Figure~\ref{fig:qualitative_large} shows the main-paper example at a larger size. The ground truth is \emph{SIL}$\rightarrow$\emph{cut bun}$\rightarrow$\emph{smear butter}. GTDA forecasts actions from other activities (e.g., \emph{crack egg}, \emph{stirfry egg}, \emph{pour water}): its samples are diverse but inconsistent with the observed procedure. MANTA predicts the correct order but adds a \emph{take plate} that does not occur, ends \emph{cut bun} too early and appends \emph{put toppingOnTop}. ActFusion predicts the correct order but overestimates \emph{cut bun} and ends with a spurious \emph{SIL}. DELTA predicts exactly the ground-truth sequence, with no hallucinated or missing actions; its only error is an early \emph{cut bun}$\rightarrow$\emph{smear butter} boundary. Boundary and duration errors are therefore shared by all methods, including fully supervised ones.

\section{Variance}
\label{sec:variance_supp}

Results on BF and 50S average the standard splits (4 and 5, respectively). The split standard deviation of the average deterministic MoC of DELTA is $\pm3.5$ on BF and $\pm3.1$ on 50S. EGTEA has a single split; its mAP varies by about $\pm1.7$ across seeds.

\section{Datasets and Annotation Cost}
\label{sec:annotcost_supp}

The three benchmarks cover different regimes of procedural video (Table~\ref{tab:annotcost}). BF~\cite{breakfastDataset} has many short third-person videos (1{,}712 videos, 2.3\,min on average) with few segments each (${\sim}7$). 50S~\cite{50sdataset} has few, longer top-view videos (50 videos, 6.4\,min) with many fine-grained segments (${\sim}20$) and frequent transitions. EGTEA Gaze+~\cite{EGTEA} has long egocentric sessions (86 sessions, ${\sim}20$\,min) with ${\sim}120$ action instances each, separated by background. Dense supervision requires a label for every frame, i.e., locating every boundary; a transcript only requires the ordered list of actions.

\paragraph{Cost model.} We estimate dense frame-level annotation as one real-time viewing of each video plus 10\,s to place each boundary precisely, and transcript annotation as one viewing at double speed plus 2\,s to enter each label, since no boundary has to be located. For BF and 50S, whose segments tile the video, a video with $N$ segments has $N{-}1$ boundaries. For EGTEA, we count one boundary per instance, a lower bound since instances are separated by background and also need an end point. Class names are encoded with a frozen DistilBERT, so transcripts need no further annotation.

\paragraph{Results.} Transcripts reduce annotation time by $2.4\times$ on BF (54.0\,h saved) and $2.9\times$ on EGTEA (36.9\,h saved). The saving grows with video length and segment density, because the dominant cost of dense annotation, placing boundaries, disappears. On 50S, the transcript is the recipe script followed by the actor and costs no annotation; annotating it manually would still be $2.5\times$ cheaper than dense labelling. These are estimates under a simple model, but the ordering is robust: the dense cost depends on the number of boundaries, which transcripts never require.

%\input{ReproducibilityChecklist.tex}

\end{document}